\pdfoutput=1
\documentclass[letterpaper]{article} 
\usepackage[preprint]{aaai2027}  
\usepackage[hyphens]{url}  
\usepackage{graphicx} 
\usepackage{natbib}  
\usepackage{caption} 
\usepackage{amsmath,amssymb,amsthm,mathtools}
\usepackage{booktabs}
\usepackage{subcaption}
\usepackage{algorithm}
\usepackage{algpseudocode}

\newtheorem{theorem}{Theorem}[section]
\newtheorem{proposition}[theorem]{Proposition}
\newtheorem{lemma}[theorem]{Lemma}
\newtheorem{corollary}[theorem]{Corollary}

\theoremstyle{remark}
\newtheorem{remark}[theorem]{Remark}

\newcommand{\M}{\mathcal{M}}
\newcommand{\R}{\mathbb{R}}
\newcommand{\E}{\mathbb{E}}
\newcommand{\Pb}{\mathbb{P}}
\newcommand{\dgeo}{d}
\newcommand{\Cut}{\mathrm{Cut}}
\newcommand{\diam}{\mathrm{diam}}
\newcommand{\supp}{\mathrm{supp}}
\newcommand{\dec}{\mathrm{dec}}
\newcommand{\vth}{v_\theta}
\newcommand{\gO}{\mathcal{O}}

\title{Straight Flows on Curved Spaces: Optimal Couplings and Spectral Chords for Riemannian Flow Matching}
\author{
    Wenjie Cai\textsuperscript{\rm 1,2},
    Zhe Zhao\textsuperscript{\rm 3},
    Nianping Liu\textsuperscript{\rm 3}\corresponding
}
\affiliations{
    \textsuperscript{\rm 1}School of Electrical and Information Engineering, Chengdu Qinggong Polytechnic University, Chengdu, China\\
    \textsuperscript{\rm 2}School of Computer Science and Technology, Southwest University of Science and Technology, Mianyang, China\\
    \textsuperscript{\rm 3}Department of Genetics, Stanford University, CA, USA\\
    cwj@cdqg.edu.cn, ehz0002@stanford.edu, nianping@stanford.edu
}

\begin{document}

\maketitle

\begin{abstract}
Riemannian flow matching (RFM) regresses conditional velocities along
geodesics, simulates its paths numerically on meshes, and fixes two inputs
beyond the network: the coupling that pairs noise with data and the
conditional path family.  We optimize both, guided by one thesis: few-step
generation on a manifold depends on how straight the transport trajectories
are, not on how smooth the velocity field is.  We prove that the RFM
objective splits exactly into a reducible fit term and an irreducible
conditional-variance floor set by the coupling.  Building on the classical
non-crossing property of optimal transport, we show that the floor is zero
for every coupling that minimizes the expected squared geodesic distance on
a complete manifold, including the optimal plan inside each training batch.
On compact manifolds with an absolutely continuous base, optimal couplings
also avoid the cut locus, where independent pairing yields discontinuous
targets, a failure mode with no Euclidean analogue.  For the population
optimal map and the exact field, exponential-map Euler sampling is exact at
any step count.  We then remove RFM's last simulation with \emph{spectral
chords}, closed-form paths that decode straight lines in the
Laplace--Beltrami embedding and train $13\times$ faster.  Optimal coupling
makes these chords viable: independently paired chords teleport across the
embedded medial axis ($94\%$ on a genus-$1$ mesh, $11\%$ under optimal
coupling), and our endpoint bound separates the fit from this defect, which
the coupling shrinks $12\times$.  Across spheres, tori, hyperbolic planes,
SPD manifolds, meshes, four earth-science benchmarks, and fire and flood
events on a real land mesh, optimal couplings lower irreducible training
floors $15$--$80\times$ and reach converged quality at a shared threshold in
$2$--$8$ Euler steps, versus $12$--$20$ for independent pairing.
\end{abstract}

\begin{links}
    \link{Code}{https://github.com/wenjie-cai-cdqg/rocfm}
\end{links}

\section{Introduction}
\label{sec:intro}

\begin{figure*}[t]
\centering
\includegraphics[width=0.57\linewidth]{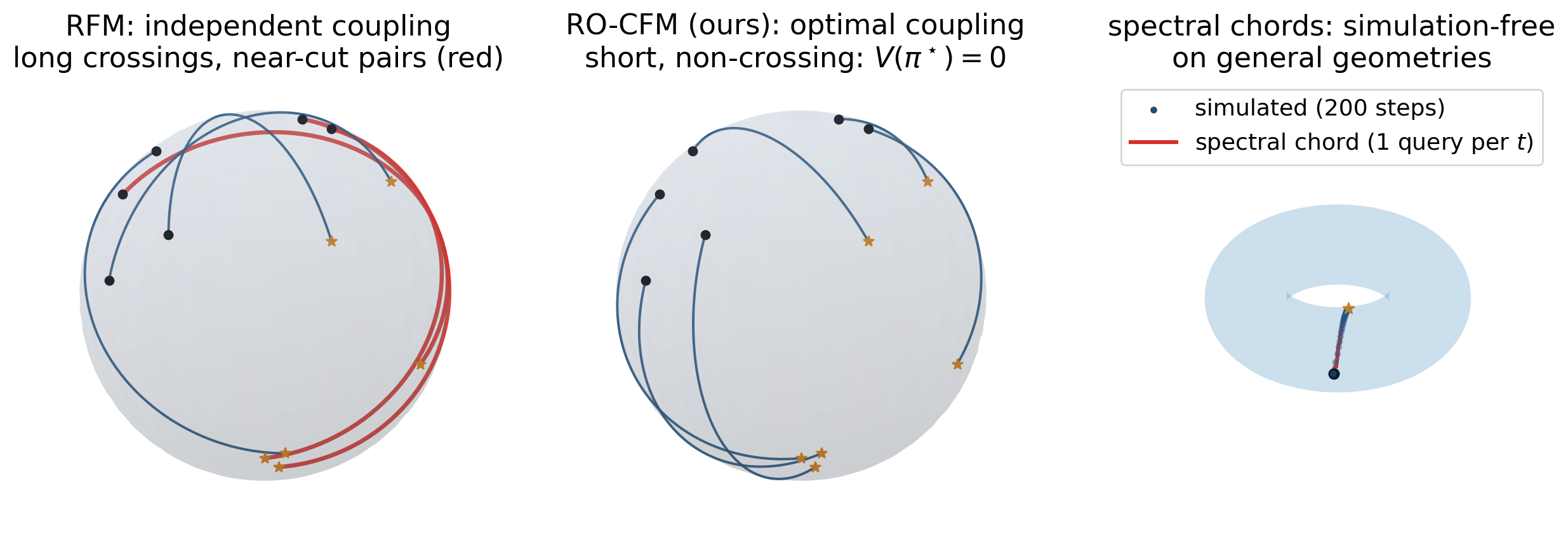}
\caption{\textbf{Two design choices RFM leaves at their defaults.}
\textbf{Left, middle:} the \emph{coupling} on $S^2$.  Independent pairing
draws long, crossing geodesics, some nearly antipodal (red: endpoints near
the cut locus, Proposition~\ref{prop:cutlocus}).  The optimal coupling draws
short geodesics that never cross at equal times with distinct velocities
(Theorem~\ref{thm:nocrossing}).  \textbf{Right:} the \emph{path family} on
a mesh.  RFM simulates a premetric flow ($200$ solver steps per pair), while
spectral chords give the path in closed form (one closest-face query per
time $t$).}
\label{fig:teaser}
\end{figure*}

Scientific data live on Riemannian manifolds: geophysical events on the
sphere, periodic data on tori, covariance matrices on the SPD cone,
orientations on $SO(3)$, and fields on triangulated surfaces.  Riemannian
diffusion models need heat-kernel scores that are intractable outside
symmetric spaces \citep{debortoli2022riemannian,huang2022riemannian}.
Riemannian flow matching (RFM) \citep{chen2024flow} instead regresses a
closed-form conditional velocity along geodesics and is
\emph{simulation-free} on simple manifolds.  On meshes, where closed-form
geodesics are unavailable, RFM integrates a spectral-premetric descent field
numerically and adds hundreds of sequential solver steps per batch.

This paper starts from a simple observation: beyond the network, the RFM
objective has two free inputs that prior work fixes silently, \emph{(i)~the
coupling $\pi$ pairing base samples $x_0$ with data $x_1$} and
\emph{(ii)~the conditional path family $\psi_t(x_0,x_1)$ connecting them}.
RFM uses the independent coupling $\pi_\perp = p_0\otimes p_1$ and
geodesic or premetric paths (Figure~\ref{fig:teaser}).  Both defaults
matter in ways specific to curved geometry.  Our organizing thesis is that
few-step generation on a manifold is governed by the \emph{straightness} of
the transport trajectories, not by the smoothness of the velocity field.  A
flow is straight when its marginal trajectories are constant-speed
geodesics, that is, when their covariant acceleration vanishes
(Appendix~\ref{sec:straightness}).\footnote{The appendices follow the references.}  In $\R^d$ the
distinction is invisible, because straight interpolation is already smooth.
The \emph{optimal transport} (OT) coupling pairs samples so as to minimize
the expected squared geodesic distance.  It makes geodesic transport as
straight as the topology allows and removes the variance and cut-locus
penalties that would otherwise make geodesic flows unusable.  The smooth
alternative, the heat/score probability flow, is an order of magnitude
stiffer (Section~\ref{sec:straight}).

\paragraph{The coupling sets the loss floor and cut-locus stability.}
We prove (Theorem~\ref{thm:floor}) that the RFM loss of \emph{any} network
splits into a reducible fit term and a conditional-variance floor $V(\pi)$
set by the coupling and path family.  Under independent pairing, curved
geometry creates two distinct penalties: diameter-scale crossings inflate
$V(\pi)$, and near-antipodal pairs hit the \emph{cut locus}, where the
geodesic target jumps and its endpoint sensitivity diverges like
$\dgeo/\sin\dgeo$ (Proposition~\ref{prop:cutlocus}).  The optimal coupling
removes both penalties.  As a CFM consequence of classical non-crossing
\citep[Thm.~7.30]{villani2009optimal}, every $\dgeo^2$-optimal plan on any
complete manifold has $V(\pi^\star)=0$ (Theorem~\ref{thm:nocrossing}).
Unlike Euclidean large-batch or Monge limits
\citep{pooladian2023multisample,tong2024improving}, this identity needs no
density or Monge map, so it holds exactly inside every training batch.  On
compact manifolds with an absolutely continuous base, optimal plans also
evacuate the cut locus (Proposition~\ref{prop:otcut}), resolving an
instability with no analogue in $\R^d$.  For the population optimal map and
the exact field, \emph{exponential-map Euler integration is exact at any
step count} (Corollary~\ref{cor:euler}).

\paragraph{The path family need not be simulated, and the coupling controls its defect.}
On meshes, RFM's spectral premetric is a Euclidean distance in the
Laplace--Beltrami embedding $\Phi$, whose image $\Phi(\M)$ is a
piecewise-linear surface.  We therefore define conditional paths as
\emph{decoded chords} $x_t=\dec\!\big((1{-}t)\Phi(x_0)+t\Phi(x_1)\big)$,
each point one closed-form closest-triangle query.  A \emph{continuous}
decode is a valid conditional path (Lemma~\ref{lem:marginalization}).  A
decode that crosses the embedded medial axis \emph{teleports} and leaves an
explicit jump defect (Proposition~\ref{prop:chordvalid}).  Chords remove the
last simulation in RFM ($13\times$ faster training) and form a \emph{local}
family: $94\%$ of independently coupled paths on a genus-$1$ mesh jump,
versus $11\%$ under the OT coupling (Proposition~\ref{prop:chordlocal}).  The optimal
coupling is thus the mechanism that controls the defect of the path family,
not only an accelerant.  Proposition~\ref{prop:chordbound} bounds the
endpoint $W_1$ error, up to a Lipschitz factor, by the regression fit plus
the teleport defect, which the coupling shrinks $12\times$.  The bound is
rigorous under its assumptions and a qualitative decomposition for the
learned sampler (Appendix~\ref{app:chords}).

\paragraph{Contributions.}
\textbf{(1)}~An exact fit-plus-floor decomposition of the Riemannian CFM
objective (Theorem~\ref{thm:floor}).
\textbf{(2)}~A zero-floor theorem for every $\dgeo^2$-optimal coupling on
any complete manifold, a CFM consequence of classical OT non-crossing that
holds inside every training batch, with exact exponential-map Euler
sampling for the population Monge plan (Theorem~\ref{thm:nocrossing},
Corollary~\ref{cor:euler}).
\textbf{(3)}~A cut-locus analysis of why independent coupling is harmful on
compact manifolds and why optimal plans avoid the cut locus
(Propositions~\ref{prop:cutlocus}--\ref{prop:otcut}).
\textbf{(4)}~Spectral chords: closed-form conditional paths on any
triangulated geometry, with exactness, cost, and locality results and an
endpoint bound that separates the fit from the teleport defect
(Propositions~\ref{prop:chordvalid}--\ref{prop:chordbound}).  They make RFM
\emph{training} simulation-free end to end.
\textbf{(5)}~RO-CFM: one manifold-agnostic implementation, tested on $S^2$,
flat tori, $\mathbb H^2$, SPD manifolds, two meshes, four earth benchmarks,
and a real land mesh, with every theoretical quantity measured directly.

\section{Related work}
\label{sec:related}

\paragraph{Euclidean flow matching and couplings.}
Flow matching regresses a velocity field against conditional targets matching
a prescribed probability path
\citep{lipman2023flow,liu2023flow,albergo2023stochastic}.  In $\R^d$,
minibatch OT couplings straighten flows and lower transport cost
\citep{pooladian2023multisample,tong2024improving,klein2023equivariant},
resting on classical non-crossing \citep[Thm.~7.30]{villani2009optimal}.
\citet[Thm.~4.2]{pooladian2023multisample} show that the optimal CFM loss
vanishes in the large-batch limit under assumptions that include a source
density and a continuous OT map, and \citet[Prop.~B.2]{tong2024improving} show zero variance for a
Monge map as noise vanishes.  Theorem~\ref{thm:nocrossing} states the exact
Riemannian CFM consequence: $V(\pi^\star)=0$ for every $\dgeo^2$-optimal
plan on any complete manifold, cut locus included, with no density or Monge
assumption, so it holds inside every training batch.

\paragraph{OT couplings on manifolds.}
Recent methods apply minibatch OT on specific manifolds.  FoldFlow-OT
\citep{bose2024se3} solves exact minibatch OT on $SE(3)$, whose $SO(3)$
factor has a cut locus, without proving a floor identity or analyzing
cut-locus instability.  Fisher-Flow \citep{davis2024fisher} proves unique
interior velocities on the positive orthant of the sphere (uniquely
geodesic, no cut locus) and uses entropic Sinkhorn plans, which this result
does not cover (Appendix~\ref{app:ablations}).  Statistical flow matching
\citep{cheng2024categorical} pairs batches by OT and interpolates along
Fisher--Rao geodesics, and
other methods target Lie groups \citep{sherry2025lie} or the Stiefel
manifold \citep{cheng2025stiefel}.  On simple manifolds, we use the same
squared-geodesic minibatch OT principle.  Our framework adds the
complete-manifold floor and cut-locus analysis (Section~\ref{sec:theory}),
spectral-embedding OT pairing on meshes, and simulation-free spectral chords
whose medial-axis defect this coupling controls (Section~\ref{sec:chords}).
Metric flow matching \citep{kapusniak2024metric} learns an ambient metric
for an unknown manifold, so its samples are not confined to a given surface
and comparison requires adapting it.

\paragraph{Generative models on manifolds.}
Riemannian CNFs \citep{mathieu2020riemannian,lou2020neural}, Moser flows
\citep{rozen2021moser}, and probability-path matching
\citep{benhamu2022matching} need ODE likelihoods, network divergences, or
tractable path densities in training.  Riemannian diffusions approximate
heat-kernel scores \citep{debortoli2022riemannian,huang2022riemannian}.
Bridge mixtures \citep{jo2024riemannian} and stochastic geodesic
interpolants \citep{zhu2025riemannian} avoid score estimation and sit at
the smooth-field end of the trade-off in Section~\ref{sec:straight}.  RFM
\citep{chen2024flow}, also used for robot motion policies
\citep{braun2024riemannian}, simulates premetric flows on general
geometries, which our chords remove.  Flow maps and consistency models
\citep{woo2026riemannian,cheng2025riemannian} pursue few-step generation
at the sampler level.  Optimal couplings straighten the ODE itself and
compose with them.

\paragraph{Meshes and spectral geometry.}
Manifold diffusion fields \citep{elhag2024manifold} use Laplace--Beltrami
eigenfunctions as coordinates for functions on a manifold, while we use
them to build transport paths for points on it.  Conformal generative
modeling \citep{rowbottom2023conformal} maps genus-$0$ surfaces to the
sphere, while chords handle any topology and boundary.  Spectral geodesic
flow matching \citep{sfmg2025spectral} embeds graphs, while our chords move
points on a fixed mesh through its own embedding.  Spectral embeddings go
back to heat-kernel embeddings \citep{berard1994embedding} and diffusion
maps \citep{coifman2006diffusion}, and our commute-time and biharmonic
premetrics come from \citet{chen2024flow}.

\section{Background: Riemannian conditional flow matching}
\label{sec:background}

This section fixes notation, states the RFM objective, and explains
couplings and the variance floor in words.  Let $(\M,g)$ be a smooth, complete, connected Riemannian manifold,
isometrically embedded in $\R^n$, with all quantities computed in ambient
coordinates via tangential projections.  We
write $\dgeo$, $\exp_x/\log_x$, $\Cut(x)$, $\diam(\M)$, $\|\cdot\|_{g(x)}$
for distance, exponential/logarithm, cut locus, diameter, and metric
norm.  Completeness guarantees minimizing geodesics (Hopf--Rinow), and
Riemannian manifolds are \emph{nonbranching}: a geodesic is determined by
position and velocity at any single time.

Given a base law $p_0$ and data law $p_1$ on $\M$, a \emph{coupling}
$\pi\in\Pi(p_0,p_1)$ is a joint law with these marginals.  A \emph{conditional
path family} is a measurable map $(x_0,x_1)\mapsto(\psi_t(x_0,x_1))_{t\in[0,1]}$
with $\psi_0=x_0$, $\psi_1=x_1$, $t\mapsto\psi_t$ absolutely continuous, and
conditional velocity $u_t(x_0,x_1)=\tfrac{d}{dt}\psi_t\in T_{\psi_t}\M$.  The
Riemannian CFM objective is
\begin{multline}
\label{eq:cfm}
\mathcal L(\theta)
=\E_{t\sim U[0,1]}\,\E_{(x_0,x_1)\sim\pi}\\
\big\|\vth\big(t,\psi_t(x_0,x_1)\big)-u_t(x_0,x_1)\big\|^2_{g(\psi_t)} .
\end{multline}
On \emph{simple} manifolds (spheres, tori, hyperbolic space, SPD), RFM takes
the constant-speed geodesic $\psi_t=\exp_{x_0}(t\log_{x_0}x_1)$, so that
$\|u_t\|_g=\dgeo(x_0,x_1)$ for all $t$.  On \emph{general geometries} it takes
the flow of
$u_t=-\tilde\dgeo(x_0,x_1)\,\nabla\tilde\dgeo(\cdot,x_1)/\|\nabla\tilde\dgeo(\cdot,x_1)\|_g^2$
for a spectral premetric $\tilde\dgeo$, obtained by numerical integration.

\paragraph{Couplings and the floor in words.}
A coupling is the rule that pairs base samples with data samples.  RFM
pairs them independently, $\pi_\perp=p_0\otimes p_1$.  The OT coupling
$\pi^\star$ minimizes the expected squared geodesic distance
$\E_\pi[\dgeo^2(x_0,x_1)]$.  We compute it in each batch by exact
assignment, with the distance taken in the spectral embedding on meshes
(Section~\ref{sec:method}).  When coupled paths cross the same point $x$ at
the same time $t$ with different velocities, a network that sees only
$(t,x)$ can at best output their mean.  The remaining disagreement, averaged
over $t$ and $x$, is the floor $V(\pi)$ of Theorem~\ref{thm:floor}, a loss
no network can remove (notation in Table~\ref{tab:notation}).

\begin{table}[t]
\centering
\caption{Notation (top) and the two settings (bottom).  $\pi_B$ is the OT
plan of a batch of size $B$.  Guarantees under OT:
Theorem~\ref{thm:nocrossing} and Proposition~\ref{prop:otcut} (smooth),
Propositions~\ref{prop:chordlocal}--\ref{prop:chordbound} (mesh).}
\label{tab:notation}
\footnotesize
\setlength{\tabcolsep}{3pt}
\begin{tabular}{@{}lll@{}}
\toprule
$\pi_\perp$ & \multicolumn{2}{l}{independent coupling $p_0\otimes p_1$ (RFM)} \\
$\pi^\star$, $\pi_B$ & \multicolumn{2}{l}{OT coupling (RO-CFM)} \\
$V(\pi)$ & \multicolumn{2}{l}{variance floor (Theorem~\ref{thm:floor})} \\
$\Phi$ & \multicolumn{2}{l}{spectral embedding of a mesh} \\
\midrule
 & smooth manifold & mesh \\
\midrule
OT cost & $\dgeo^2(x_0,x_1)$ & $\|\Phi(x_0)-\Phi(x_1)\|^2$ \\
path $\psi_t$ & geodesic & decoded chord \eqref{eq:chord} \\
under OT & zero floor & few jumps \\
 & no cut-locus mass & defect bound \\
\bottomrule
\end{tabular}
\end{table}

Formally, define the \emph{marginal velocity}
$\bar u_t(x)=\E_\pi[u_t\mid\psi_t=x]$ and the marginal path
$p_t=\mathrm{law}(\psi_t)$.  Then:

\begin{lemma}[Marginalization; couplings are free parameters]
\label{lem:marginalization}
Let $\pi\in\Pi(p_0,p_1)$ be any coupling and $\psi$ any conditional path
family as above with $\E_\pi\!\int_0^1\|u_t\|_{g}\,dt<\infty$.  Then
$(p_t,\bar u_t)$ satisfies the continuity equation on $\M$ with
$p_0,p_1$ as endpoints, and
$\nabla_\theta\mathcal L$ coincides with the gradient of the marginal
regression $\E_{t}\E_{x\sim p_t}\|\vth(t,x)-\bar u_t(x)\|^2_{g}$.
\end{lemma}

The Euclidean statement is standard \citep{lipman2023flow,tong2024improving},
and the manifold proof, including measurability at the cut locus, is in
Appendix~\ref{app:marginalization}.

\section{The coupling: variance floors, no crossing, and the cut locus}
\label{sec:theory}

This section splits the loss into a fit term and a floor, shows that optimal
couplings have zero floor, isolates the cut-locus effect that is specific to
curved spaces, and explains why straightness matters more than smoothness.

\subsection{An exact decomposition of the objective}

Pairing a batch by \emph{any} data-dependent permutation preserves both
marginals exactly, so every batch size trains a consistent model
(Proposition~\ref{prop:minibatch}, Appendix~\ref{app:floor}), as
\citet[Lemma~4.1]{pooladian2023multisample} show in $\R^d$.

\begin{theorem}[Variance floor]
\label{thm:floor}
Fix a coupling $\pi$ and a path family $\psi$ with
$\E_\pi\!\int_0^1\|u_t\|_{g}^2\,dt<\infty$ ($=\E_\pi[\dgeo^2]$ for
geodesic paths), and define
$V(\pi;\psi)=\E_{t}\,\E_{x\sim p_t}\operatorname{Var}_\pi\!\big(u_t\mid\psi_t=x\big)$
where $\operatorname{Var}(U)=\E\|U-\E U\|_{g}^2$; we write $V(\pi)$ when $\psi$ is fixed by context.  For every $\theta$,
\[
\begin{gathered}
\mathcal L(\theta)
=\underbrace{\E_t\,\E_{x\sim p_t}\big\|\vth(t,x)-\bar u_t(x)\big\|_{g(x)}^2}_{\text{reducible}}
+V(\pi),\\
\text{so}\quad
\inf_{v\in L^2(dt\,p_t)}\mathcal L(v)=V(\pi),\ \ \text{attained at }v=\bar u.
\end{gathered}
\]
\end{theorem}

A network class $\Theta$ adds its approximation error,
$\inf_{\theta\in\Theta}\mathcal L=V(\pi)+\inf_{\theta\in\Theta}\E\|\vth-\bar u\|^2_{g}$.
The residual $u_t-\bar u_t$ enters the stochastic gradients additively, so a
large floor adds gradient noise.  Its effect on the parameter gradients also
depends on the network Jacobian and the batch size.  The proof is elementary
(Appendix~\ref{app:floor}) and turns ``which coupling?'' into minimizing $V$.

\subsection{Optimal couplings have zero floor}
\label{sec:zerofloor}

\begin{theorem}[$\dgeo^2$-optimal geodesic couplings have zero floor]
\label{thm:nocrossing}
Let $\M$ be complete and nonbranching, let $\psi$ be constant-speed minimizing
geodesics, let $p_0,p_1\in\mathcal P_2(\M)$ (finite second moments, so the
cost is finite and minimizers exist), and let $\pi^\star\in\Pi(p_0,p_1)$ be
\emph{any} minimizer of
$\E_\pi[\dgeo^2(x_0,x_1)]$.  Then for every
$t\in(0,1)$, the conditional velocity is $\pi^\star$-a.s.\ a function of
$(t,\psi_t)$; consequently $V(\pi^\star)=0$.
\end{theorem}

\begin{proof}[Proof sketch]
If two supported pairs ride geodesics of speeds $a,b$ crossing at an interior
time $t$, the triangle inequality through the crossing point gives
$\dgeo(x_0,x_1')^2+\dgeo(x_0',x_1)^2\le a^2+b^2-2t(1{-}t)(a-b)^2$.  Cyclical
monotonicity of $\supp\pi^\star$ forces equality, so $a=b$ and both swapped
concatenations are minimizing geodesics.  They are smooth at the junction,
so the two velocities agree there.  Nonbranching upgrades this to
$\pi^\star$-a.s.\ functional dependence of $u_t$ on $(t,\psi_t)$
(Appendix~\ref{app:nocrossing}).
\end{proof}

\begin{remark}[Relation to the cost bound]
\label{rem:costbound}
The elementary bound $V(\pi)\le\E_\pi[\dgeo^2]=:C(\pi)$
(Appendix~\ref{app:floor}) already suggests OT.
Theorem~\ref{thm:nocrossing} is strictly stronger: the floor
\emph{vanishes}, and estimated floors drop far more than costs
($80\times$ vs.\ $8.5\times$ on $S^2$).  Unlike the theorem, the cost bound
survives on general geometries (Section~\ref{sec:chords}).  Optimality is
sufficient for $V(\pi)=0$ but not necessary: the floor vanishes exactly when
$u_t$ is a.s.\ a function of $(t,\psi_t)$, and Appendix~\ref{app:nocrossing}
gives a non-optimal example.  Optimality is the condition that one can
compute from samples.
\end{remark}

\begin{corollary}[One-step exactness of exponential-map Euler]
\label{cor:euler}
Assume additionally the \emph{Monge} case:
$\pi^\star=(\mathrm{id},T)_\#p_0$ with $p_0$-a.e.\ unique minimizing
geodesics, which holds for absolutely continuous $p_0$ on compact or
Hadamard manifolds (Proposition~\ref{prop:otcut}(i) and its proof).  Then the
marginal path is the displacement interpolation, every sample trajectory is
the constant-speed geodesic $\gamma_x(t)=\exp_x(t\log_xT(x))$, and
$\bar u_t(\gamma_x(t))=\dot\gamma_x(t)$ for every $t\in[0,1)$, $p_0$-a.s.  If $\vth=\bar u$, the update
$x\mapsto\exp_x\!\big(\Delta t\,\vth(t,x)\big)$ satisfies
$\exp_{\gamma(t)}(\Delta t\,\dot\gamma(t))=\gamma(t{+}\Delta t)$: integration is exact for
\emph{any} step partition, and $\mathrm{NFE}=1$ suffices (the hypothesis
is necessary; Appendix~\ref{app:nocrossing}).  Under $\pi_\perp$
the marginal trajectories are generically non-geodesic, and Euler
integration incurs an $\gO(1/\mathrm{NFE})$ error whose constant is the covariant
acceleration $\|D_t\bar u\|$.
\end{corollary}

Corollary~\ref{cor:euler} covers the population Monge plan, the exact
marginal field, and exponential-map Euler steps.  For learned fields and
projected Euler steps we measure the step count (E3 in
Section~\ref{sec:experiments}).  At a finite batch size $B$, two facts hold
exactly: the marginals are preserved (Proposition~\ref{prop:minibatch}),
and the minibatch plan is optimal between the two \emph{empirical}
measures, so Theorem~\ref{thm:nocrossing} gives a zero floor inside each
batch.  Mixing across batches reintroduces variance
\citep{fatras2020learning}.  For absolutely continuous $p_0$ the population
plan is unique \citep{mccann2001polar}, and empirical plans converge weakly
to it.  The measured cross-batch floor $\widehat V(\pi_B)$ falls monotonically toward
zero ($431\times$ at $B{=}4096$) and follows the empirical-OT law
$\widehat V(\pi_B)\propto B^{-\alpha(d)}$ with $\alpha=\Theta(1/d)$
(Appendix~\ref{app:dsweep}).

\subsection{What is manifold-specific: the cut locus}
\label{sec:cutlocus}

In $\R^d$ the target $x_1-x_0$ is globally smooth in its endpoints; on a
curved manifold it is not, and the failure set interacts with the coupling.

\begin{proposition}[Endpoint sensitivity diverges at the cut locus]
\label{prop:cutlocus}
$\log_{x_0}x_1$ is smooth off $\{x_1\in\Cut(x_0)\}$ and discontinuous at every
cut pair joined by two distinct minimizing geodesics, which form a dense subset of the
cut locus \citep{bishop1977cut}.  Quantitatively, on $S^m$ the differential of $x_1\mapsto\log_{x_0}x_1$
in directions orthogonal to the geodesic has operator norm
$\dgeo/\sin\dgeo\to\infty$ as $\dgeo\to\pi$ (inverse Jacobi decay;
Appendix~\ref{app:cutlocus}).  Any coupling placing mass near cut pairs feeds
the regression direction-unstable targets of near-diameter
speed; the independent coupling on a compact manifold with spread marginals
does so with constant probability per batch.
\end{proposition}

\begin{proposition}[Optimal plans and the cut locus]
\label{prop:otcut}
(i)~If $\M$ is compact and $p_0$ absolutely continuous, the optimal plan is induced by a map
$T(x)=\exp_x(-\nabla\phi(x))$ with $T(x)\notin\Cut(x)$ for $p_0$-a.e.\ $x$
\citep{mccann2001polar,cordero2001riemannian}: $\pi^\star$ assigns the cut
locus zero mass and a.s.-unique targets.
(ii)~Within a minibatch, cyclical monotonicity forbids any assignment
improvable by swapping two pairs; near-diameter pairs are the most expensive
and are eliminated whenever the batch admits a shorter rematching.
(iii)~If the marginals force cut crossings (e.g.\ $p_0$ at a point,
$p_1$ at its antipode), no coupling avoids them.  Since (ii) depends on the
batch geometry, we report the measured near-cut mass, the fraction of pairs
with $\dgeo(x_1,\Cut(x_0))<0.1\pi$ (E1).
\end{proposition}

Propositions~\ref{prop:cutlocus}--\ref{prop:otcut} isolate a
target-instability mechanism with no Euclidean counterpart, distinct from
the floor, and the experiments separate the two.  On the hyperbolic plane,
whose cut locus is empty, the floor still falls $38.6\times$ under the OT
coupling (cost $5.1\times$).  On $S^2$, a coupling that only avoids the cut
locus leaves the floor near the independent level (Section~\ref{sec:experiments}).

\begin{figure*}[t]
\centering
\includegraphics[width=0.72\linewidth]{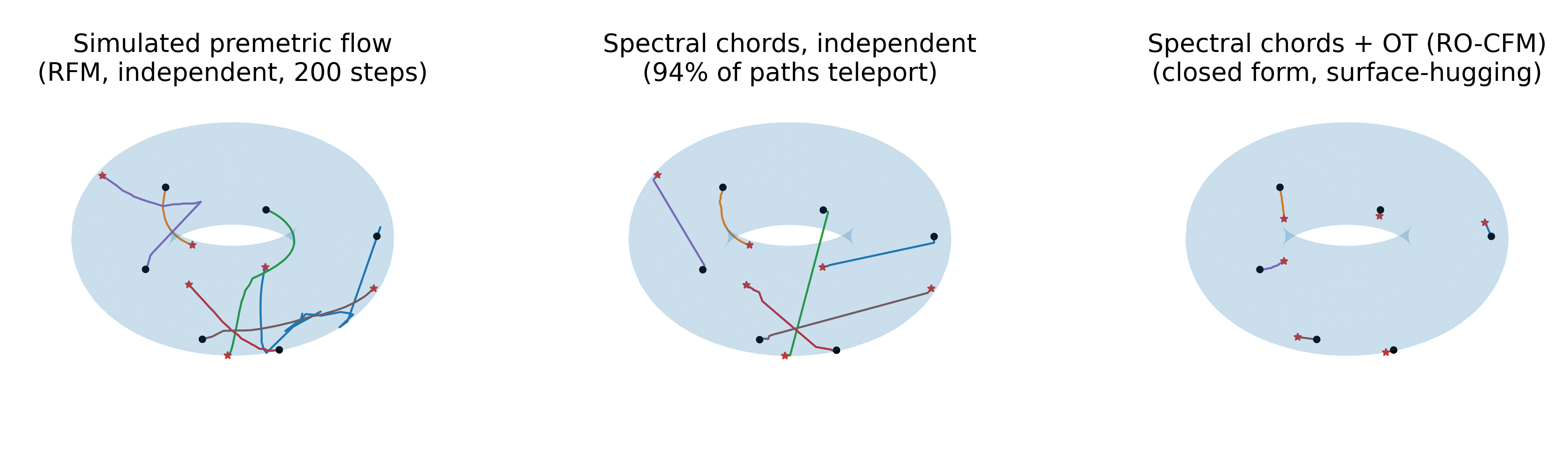}
\caption{\textbf{The coupling controls the chord defect} on a genus-$1$
mesh.  Left: simulated premetric flow (RFM, independent, $200$ solver
steps per pair).  Middle: chords with independent pairing teleport across
the medial axis ($94\%$).  Right: chords with the OT coupling (RO-CFM)
stay on the surface ($11\%$ residual, single-face scale).}
\label{fig:meshnec}
\end{figure*}

\subsection{Straightness, not smoothness}
\label{sec:straight}

Once the coupling neutralizes the cut locus, the non-smoothness of geodesic
supervision (Proposition~\ref{prop:cutlocus}) is no liability.  The
sharpest smooth competitor, the closed-form heat/score probability flow, is
exact and training-free on $\mathbb T^2$.  It still needs ${\approx}50$
Euler steps ($W_1$ $0.74$/$0.22$/$0.13$ at NFE $1$/$16$/$50$), or
${\approx}8$ with a sharpened schedule $s\propto(1{-}t)^3$, while the
trained RO-CFM flow needs $1$--$2$ ($0.14$ at one step).  Straightness, not
smoothness, governs few-step generation (Appendix~\ref{sec:straightness}).

\section{Method}
\label{sec:method}

This section turns the theory into an algorithm: the RO-CFM coupling for any
manifold (Section~\ref{sec:rocfm}) and spectral chords for meshes
(Section~\ref{sec:chords}).

\subsection{Riemannian OT couplings (RO-CFM)}
\label{sec:rocfm}

Each batch needs the $B\times B$ cost matrix $C_{ij}=\dgeo^2(x_0^i,x_1^j)$
in the manifold's own distance.  It is closed form on simple manifolds and
needs one eigendecomposition per entry on SPD.  On meshes the spectral
premetric is Euclidean in the embedding, so the matrix costs $B$
projections and $B^2$ distances.  We solve the assignment exactly
(Hungarian, $\gO(B^3)$) or entropically (Sinkhorn, $\gO(KB^2)$ for $K$
iterations, marginals exact in expectation), and train the
\emph{unchanged} RFM loss on the reassigned pairs
(Algorithm~\ref{alg:rocfm}, Appendix~\ref{app:algorithm}).  Sampling and
likelihood evaluation are untouched.  Proposition~\ref{prop:minibatch}
keeps the model consistent at every batch size, and for geodesic paths
Theorem~\ref{thm:nocrossing} makes the floor zero inside each batch.

\subsection{Spectral chords: simulation-free paths on general geometries}
\label{sec:chords}

Let $\{(\lambda_i,\varphi_i)\}_{i\le k}$ be the first Laplace--Beltrami
eigenpairs of a triangulated surface (cotangent Laplacian, lumped mass), and
$\Phi(x)=\big(w(\lambda_i)\varphi_i(x)\big)_{i\le k}$ the weighted
embedding.  Its Euclidean distance is the biharmonic, commute-time, or
diffusion premetric of \citet{chen2024flow}, so chord decode and OT cost
reuse RFM's eigendecomposition.  Because $\varphi_i$ is stored at
vertices and interpolated barycentrically, $\Phi(\M)\subset\R^k$ is a
piecewise-linear surface, and the closest point of $\Phi(\M)$ to any $c\in\R^k$ is
computed in closed form by the $k$-dimensional analogue of a closest-point-on-mesh
query.  Writing $\dec(c)$ for that point mapped back to $3$D barycentric
coordinates, we define
\begin{equation}
\label{eq:chord}
x_t=\dec\!\big((1{-}t)\,\Phi(x_0)+t\,\Phi(x_1)\big),\quad
u_t=\tfrac{d}{dt}x_t
\end{equation}
(forward-mode, face frozen per query).

\begin{proposition}[Endpoint exactness; validity regime]
\label{prop:chordvalid}
If $\Phi$ is injective on $\M$ (smooth closed manifolds: finitely many
eigenfunctions suffice, \citealp{berard1994embedding}; the discrete PL
construction is \emph{verified} via the separation radius $\rho(h)$ of
Proposition~\ref{prop:chordbound}), then $\dec(\Phi(x))=x$: the chord
path~\eqref{eq:chord} reproduces $x_0,x_1$ exactly and $t\mapsto x_t$ is
piecewise affine with finitely many jumps.  A \emph{continuous} decode is
absolutely continuous, so Lemma~\ref{lem:marginalization} applies verbatim;
in general the identity holds up to an explicit jump defect
(Propositions~\ref{prop:chordlocal}--\ref{prop:chordbound}).
\end{proposition}

\begin{proposition}[Cost]
\label{prop:chordcost}
Computing $(x_t,u_t)$ costs one closest-triangle query per
$(t,\mathrm{pair})$, that is, $\gO(Fk)$ parallel arithmetic instead of
a sequential solve, with $t$ i.i.d.\ per sample as on simple
manifolds.  Measured: $8.5$ vs.\ $196.5$\,ms per $256$-batch ($4{,}096$
faces, $23\times$), and end-to-end training is $13\times$ faster
(Table~\ref{tab:mesh}).
\end{proposition}

\begin{proposition}[Locality: the coupling controls the defect]
\label{prop:chordlocal}
$\dec$ is discontinuous only where the chord crosses the medial axis of
$\Phi(\M)$, and for distant pairs this is generic.  Truncated embeddings
map far-apart regions to nearly orthogonal directions, so long chords pass
far from $\Phi(\M)$, the nearest-face assignment flips mid-chord, and the
decoded path teleports, which enters the identity as a defect
(Appendix~\ref{app:chords}).  On a genus-$1$ mesh (diameter ${\approx}2.9$),
$94.0\%$ of independently coupled paths jump, with mean largest step
$1.25$.  Under the OT coupling \emph{in the same embedding}, $11.0\%$ jump, with mean
largest step $0.071$, one face element (Figure~\ref{fig:meshnec}).  Chord
paths are exact conditional paths precisely when the decode stays
continuous, which is generic for embedding-close pairs, and minibatch OT
minimizes exactly the embedding distance that governs the crossing.
\end{proposition}

\begin{table*}[t]
\centering
\caption{Simple manifolds ($3$ seeds, mean${\scriptstyle\pm}$std).  RFM:
independent coupling.  RO-CFM: OT coupling (ours).  $V$-ratio: floor
reduction $\widehat V(\pi_\perp)/\widehat V(\pi_B)$ at $B{=}256$.  Oracle:
NLL of the true density.  Conv.\ $W_1$: $W_1$ at the largest NFE ($50$,
SPD $100$).  NFE$\to$qual.: median Euler steps to reach $1.15\times$ the
mean converged $W_1$ of both arms (Appendix~\ref{app:postsub}).  SPD has no
tractable target density.}
\label{tab:simple}
\footnotesize
\setlength{\tabcolsep}{4.5pt}
\begin{tabular}{lccccccccc}
\toprule
& $V$-ratio & \multicolumn{2}{c}{final loss} & \multicolumn{3}{c}{test NLL} & conv.\ $W_1$ & \multicolumn{2}{c}{NFE$\to$qual.} \\
\cmidrule(lr){3-4}\cmidrule(lr){5-7}\cmidrule(lr){9-10}
manifold & (ours) & RFM & \textbf{RO-CFM} & RFM & \textbf{RO-CFM} & oracle & RFM / RO-CFM & RFM & \textbf{RO-CFM} \\
\midrule
$S^2$ (vMF-4) & $80\times$ & $0.767{\scriptstyle\pm0.003}$ & $\mathbf{0.006}{\scriptstyle\pm0.000}$ & $0.85{\scriptstyle\pm0.01}$ & $0.84{\scriptstyle\pm0.01}$ & $0.83$ & $0.071$ / $0.071$ & $12$ & $\mathbf{2}$ \\
$\mathbb T^2$ (wrap-5) & $58\times$ & $1.243{\scriptstyle\pm0.003}$ & $\mathbf{0.014}{\scriptstyle\pm0.000}$ & $2.03{\scriptstyle\pm0.01}$ & $2.04{\scriptstyle\pm0.00}$ & $2.03$ & $0.115$ / $0.111$ & $20$ & $\mathbf{2}$ \\
$\mathbb H^2$ (wrap-4) & $39\times$ & $2.398{\scriptstyle\pm0.008}$ & $\mathbf{0.046}{\scriptstyle\pm0.001}$ & $1.85{\scriptstyle\pm0.01}$ & $1.86{\scriptstyle\pm0.01}$ & $1.84$ & $0.116$ / $0.114$ & $20$ & $\mathbf{6}$ \\
SPD(2) & $15\times$ & $0.191{\scriptstyle\pm0.000}$ & $\mathbf{0.008}{\scriptstyle\pm0.000}$ & -- & -- & -- & $0.109$ / $0.109$ & $20$ & $\mathbf{8}$ \\
\bottomrule
\end{tabular}
\end{table*}

\begin{proposition}[Endpoint guarantee; the coupling controls it]
\label{prop:chordbound}
Let $v$ be a time-dependent $C^1$ vector field whose flow generates
$\hat p_1$ from $p_0$, with $\Lambda=\int_0^1\mathrm{Lip}\,v(t,\cdot)\,dt$,
and let $\{\Delta_r\}$ be the (a.s.\ finitely many) discontinuities of the
decoded chord paths, with jump sizes and $W_1$ in the ambient metric
(Appendix~\ref{app:chords}).  Then
\begin{multline*}
W_1\big(\hat p_1,\,p_1\big)\le
e^{\Lambda}\bigg[\Big(\int_0^1\E_{x\sim p_t}\big\|v-\bar u_t\big\|^2 dt\Big)^{1/2}\\
+\E_\pi\sum\nolimits_r|\Delta_r|\bigg],
\end{multline*}
where the first term is exactly the \emph{reducible} part of
Theorem~\ref{thm:floor}.  Moreover, a discontinuity of size $\ge h$ forces
$\ell=\|\Phi(x_0)-\Phi(x_1)\|\ge\rho(h)$, with
$\rho(h)=\min\{\|\Phi(x)-\Phi(y)\|:|x-y|\ge h\}$ the embedding's
\emph{separation radius} (injectivity modulus): pairs with $\ell<\rho(h)$
are \emph{certified} jump-free at scale $h$, and
$\Pb_\pi[\text{jump}\ge h]\le\E_\pi[\ell^2]/\rho(h)^2$, whose numerator is
precisely the OT objective in the embedding.  We certify against a rigorous
lower bound $\rho_{\mathrm{lb}}(h)\le\rho(h)$ (Appendix~\ref{app:chords}).
\end{proposition}

Proposition~\ref{prop:chordbound} is rigorous under its assumptions and a
qualitative decomposition for the learned sampler
(Appendix~\ref{app:chords}).  Propositions~\ref{prop:chordlocal}
and~\ref{prop:chordbound} are the hinge of the paper: they make the coupling
the mechanism that keeps the chord defect small, and they predict that
chords with independent pairing must underperform, which
Section~\ref{sec:experiments} confirms.

\section{Experiments}
\label{sec:experiments}

We compare two arms that differ only in the coupling: \emph{RFM
(independent)}, the baseline with $\pi_\perp$, and \emph{RO-CFM (OT
coupling, ours)}, with the minibatch OT plan.  On meshes we also state the
path family (simulated or chord).  The network, optimizer, budget, and seeds
are identical ($3$ seeds throughout).  We report four kinds of metrics: the
estimated floor $\widehat V$, the number of Euler steps (NFE) to converged
sample quality, the Wasserstein distance $W_1$ to held-out data, and the
exact held-out NLL.  Experiments E1--E8 test Sections~\ref{sec:theory}
and~\ref{sec:method} in turn.

\begin{figure}[t]
\centering
\includegraphics[width=0.85\linewidth]{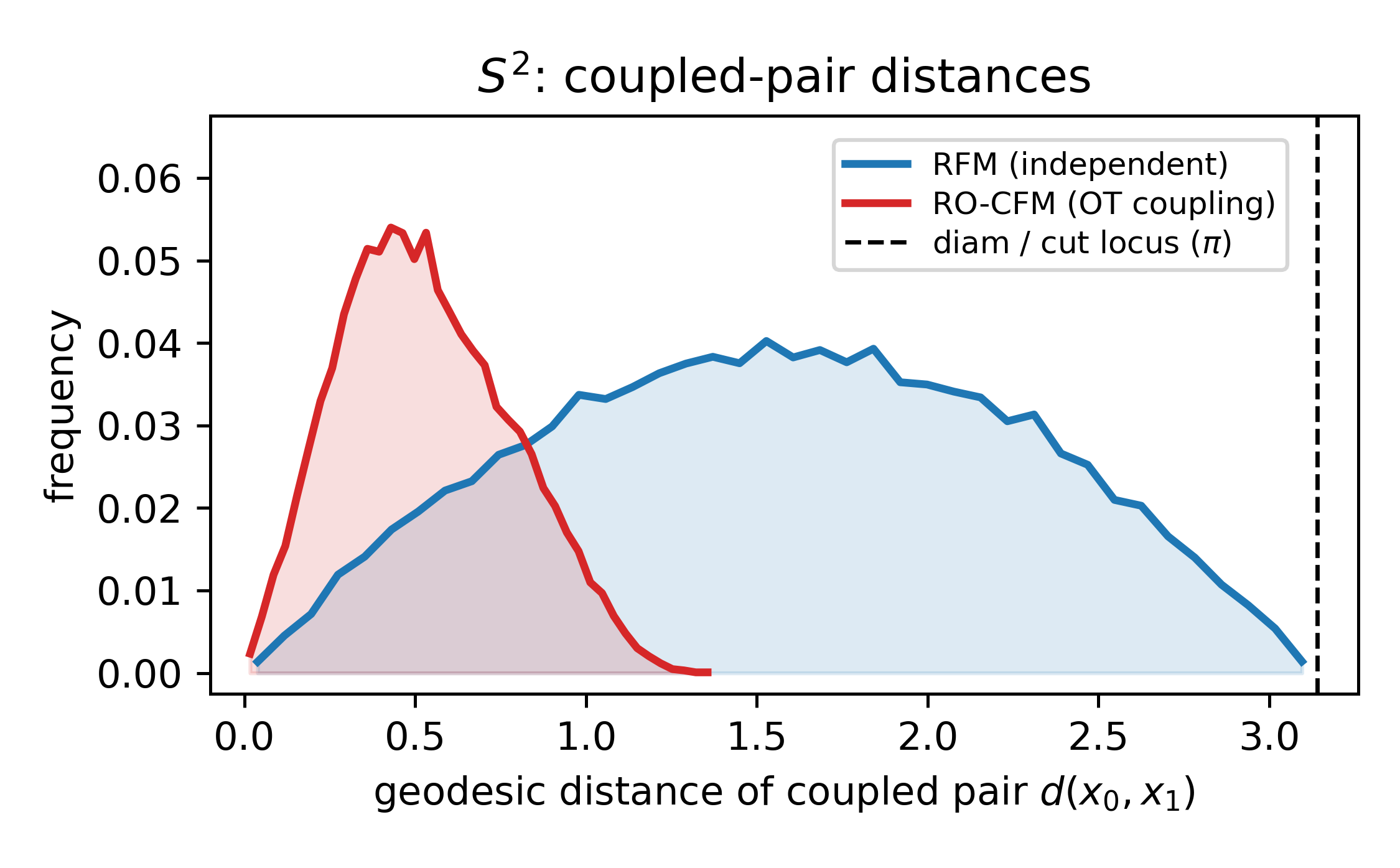}
\caption{Coupled-pair distances on $S^2$.  The OT coupling evacuates the
near-cut region ($2.5\%\!\to\!0\%$).}
\label{fig:cutlocus}
\end{figure}

\paragraph{Setup.}
$S^2$ carries a $4$-component von Mises--Fisher mixture with antipodal
modes, a deliberate cut-locus stress test.  $\mathbb T^2$ carries a
$5$-component wrapped-Gaussian mixture.  The hyperbolic plane $\mathbb H^2$
(Poincar\'e ball) carries a $4$-component wrapped-normal mixture, and its
\emph{empty} cut locus isolates no-crossing from the cut-locus mechanism.
SPD($2$) carries wrapped targets under the affine-invariant metric.  The
meshes are a genus-$1$ torus (the donut, $2{,}048$ vertices) and the Stanford bunny
with eigenfunction-squared densities.  The earth data are the four standard
datasets (volcano, earthquake, fire, flood) with $80/10/10$ splits.  As a
real general-geometry application, we model fire and flood events on the
\emph{land mesh}, the land surface cut from an icosphere by the Natural
Earth polygons (Appendix~\ref{app:landmesh}).  The floor $\widehat V(\pi)$
is a nearest-neighbor conditional-variance estimate in the loss metric, biased upward
in both arms.  Near-cut mass is the fraction of coupled pairs with
$\dgeo(x_1,\Cut(x_0))<0.1\pi$ (Appendix~\ref{app:metrics}).  $W_1$ uses
exact matching in the geodesic distance, or the spectral premetric on
meshes, and $W_1@50$ uses $50$ Euler steps.

\paragraph{E1: floors, costs, and the cut locus.}
The estimated floor falls $14.8$--$80.1\times$ across the four simple
manifolds of Table~\ref{tab:simple} and the donut mesh ($15.8\times$,
Figure~\ref{fig:varbars} in the appendix).  Near-cut mass drops from
$2.49\%$ to $0.00\%$ on $S^2$ and from $19.1\%$ to $0.00\%$ on
$\mathbb T^2$ (Figure~\ref{fig:cutlocus}).  Across batch sizes,
$\widehat V(\pi_B)$ falls monotonically while $\widehat V(\pi_\perp)$ stays
flat (Figure~\ref{fig:bsweep}).

\paragraph{E2: training floors and likelihood.}
At equal budget, RO-CFM lowers the converged loss $124\times$ on $S^2$,
$87\times$ on $\mathbb T^2$, $52\times$ on $\mathbb H^2$, and $25\times$ on
SPD (Table~\ref{tab:simple}), and $9.8\times$ on the mesh (E4--E6).  On
$S^2$ the floor ratio at the \emph{training} batch ($132\times$ at
$B{=}512$) matches the $124\times$ loss drop, so the network attains the
floor of Theorem~\ref{thm:floor} and the coupling lowers exactly that floor.
Held-out NLL sits at the oracle for both arms on $\mathbb T^2$ and
$\mathbb H^2$, so there the payoff is in few-step sampling (E3).  On the
cut-locus-stressed $S^2$, RO-CFM closes part of the oracle gap ($0.85$ to
$0.84$, oracle $0.83$).

\paragraph{E3: few-step sampling.}
RO-CFM reaches converged quality in $2$--$8$ Euler steps versus $12$--$20$
for RFM (shared-threshold medians; Table~\ref{tab:simple},
Figure~\ref{fig:fewstep}).  Its single-step self-consistency (straightness)
error is $8.8\times$/$12.6\times$/$3.5\times$ lower on
$S^2$/$\mathbb T^2$/$\mathbb H^2$, consistent with Corollary~\ref{cor:euler}.  In
higher dimensions, RO-CFM also halves NFE on $\mathbb T^{16}$, SPD($3$),
and SPD($4$) from $8$ to $4$ (Appendix~\ref{app:postsub}).

\begin{table}[t]
\centering
\caption{Real geophysical data: exact held-out NLL ($3$ seeds, equal
budget).  \textbf{Top:} the four standard $S^2$ benchmarks.  Published RFM,
at a much larger budget, reports $-7.93/-0.28/-1.86/0.42$
\citep{chen2024flow}.  \textbf{Bottom:} fire and flood on the sphere and land mesh (chords) on
the same land events (Appendix~\ref{app:landmesh}).}
\label{tab:earth}
\footnotesize
\setlength{\tabcolsep}{3pt}
\begin{tabular}{lccc}
\toprule
dataset & RFM & \textbf{RO-CFM} & $\Delta$ \\
\midrule
Volcano & $-1.830{\scriptstyle\pm0.354}$ & $\mathbf{-2.486}{\scriptstyle\pm0.326}$ & $-0.657$ \\
Earthquake & $0.410{\scriptstyle\pm0.020}$ & $\mathbf{0.238}{\scriptstyle\pm0.023}$ & $-0.172$ \\
Fire & $-0.452{\scriptstyle\pm0.057}$ & $\mathbf{-0.626}{\scriptstyle\pm0.063}$ & $-0.174$ \\
Flood & $1.083{\scriptstyle\pm0.028}$ & $\mathbf{0.931}{\scriptstyle\pm0.020}$ & $-0.152$ \\
\midrule
Fire, sphere & $-0.619{\scriptstyle\pm0.032}$ & $\mathbf{-0.771}{\scriptstyle\pm0.037}$ & $-0.152$ \\
Fire, land mesh & $0.658{\scriptstyle\pm0.087}$ & $\mathbf{-0.074}{\scriptstyle\pm0.083}$ & $-0.732$ \\
Flood, sphere & $0.867{\scriptstyle\pm0.031}$ & $\mathbf{0.692}{\scriptstyle\pm0.041}$ & $-0.175$ \\
Flood, land mesh & $1.155{\scriptstyle\pm0.024}$ & $\mathbf{0.762}{\scriptstyle\pm0.027}$ & $-0.393$ \\
\bottomrule
\end{tabular}
\end{table}

\begin{table}[t]
\centering
\caption{General geometry (genus-$1$ donut, $3$ seeds).  RO-CFM with
chords trains $13\times$ faster than original RFM at matched quality.
$^\dagger$Matched-recipe run (Appendix~\ref{app:postsub}).}
\label{tab:mesh}
\footnotesize
\setlength{\tabcolsep}{2.5pt}
\begin{tabular}{llcccc}
\toprule
 & & \multicolumn{2}{c}{$W_1@50$} & & \\
\cmidrule(lr){3-4}
paths & coupling & premetric & ambient$^\dagger$ & it/s & jump \\
\midrule
sim.\ & indep.\ (RFM) & $0.156{\scriptstyle\pm0.009}$ & $0.171{\scriptstyle\pm0.001}$ & $4.0$ & -- \\
sim.\ & OT (RO-CFM) & $\mathbf{0.107}{\scriptstyle\pm0.006}$ & $\mathbf{0.102}{\scriptstyle\pm0.003}$ & $3.9$ & -- \\
chord & indep.\ & $0.209{\scriptstyle\pm0.009}$ & $0.227{\scriptstyle\pm0.008}$ & $68.4$ & $0.94$ \\
chord & \textbf{OT (RO-CFM)} & $0.145{\scriptstyle\pm0.008}$ & $0.155{\scriptstyle\pm0.010}$ & $\mathbf{53.1}$ & $\mathbf{0.11}$ \\
\bottomrule
\end{tabular}
\end{table}

\paragraph{E4--E6: general geometries.}
The two-by-two of \{simulated, chord\}$\times$\{independent, OT\}
(Table~\ref{tab:mesh}, Figure~\ref{fig:mesh4way}) is consistent.  The OT
coupling improves converged quality for both path families and lowers the
simulated-path converged loss $9.8\times$.  Chords remove the simulation
entirely ($13\times$ faster end to end).  \emph{Chords with the OT coupling
match the original RFM within seed noise} in the premetric
($0.145{\scriptstyle\pm0.008}$ vs.\ $0.156{\scriptstyle\pm0.009}$, $3$ seeds)
and beat it in the ambient metric ($0.155$ vs.\ $0.171$).  Chords with
independent pairing are the worst configuration ($0.209$), because $94\%$
of their paths teleport, a fraction the coupling cuts to $11\%$
(Figure~\ref{fig:meshnec}).  Trained across $k{=}10$ to $160$, RO-CFM chords beat independent chords at
every $k$ in ambient $W_1@50$ (Appendix~\ref{app:postsub}).  The bunny
repeats the premetric match (RO-CFM chords $0.215{\scriptstyle\pm0.001}$
vs.\ RFM $0.218{\scriptstyle\pm0.009}$).

\paragraph{E7: earth benchmarks.}
RO-CFM improves exact held-out NLL on all four earth datasets at equal
budget ($3$ seeds; Table~\ref{tab:earth}, top: $\Delta$ of $-0.66$ to
$-0.15$ nats) on every seed (Appendix~\ref{app:ablations}).

\paragraph{E8: a real application on a general geometry.}
Table~\ref{tab:earth} (bottom) models fire and flood events on the land
mesh, their correct support.  The mesh has several connected components, so the base matches training
component weights and the coupling pairs within components
(Appendix~\ref{app:landmesh}).
\emph{(i)~Support:} sphere models put $7.0\%$/$19.9\%$ (fire/flood) of
mass over ocean (RFM $7.7\%$/$21.5\%$), while the land mesh puts none by
construction.  \emph{(ii)~The coupling gain is $2.2$--$4.8\times$
that on the sphere:} $0.73$ nats on fire and $0.39$ on flood, versus
$0.15$/$0.18$ on the sphere, because the OT coupling also removes chord
teleports (Proposition~\ref{prop:chordlocal}).  Premetric $W_1@50$ improves from
$0.61$ to $0.45$ (fire) and from $0.47$ to $0.36$ (flood).
\emph{(iii)~Robustness:} all $12$ chord runs have zero non-finite steps,
while simulated paths with the OT coupling lose $1.3\%$ (fire) and $30.7\%$
(flood) of their steps at $2.6$--$3.8$ it/s, against $26$--$31$ it/s for
chords ($3$ seeds, Appendix~\ref{app:postsub}).

\paragraph{Ablations (Appendix~\ref{app:ablations}).}
On $S^2$, a \emph{cut-locus mask} (forbidding near-cut pairs without
minimizing distance) recovers the NLL gain of RO-CFM ($0.841$ vs.\ $0.839$,
RFM $0.849$) yet leaves the floor near RFM ($0.673$ vs.\ $0.767$).
Cost-minimizing plans collapse it (Sinkhorn $0.043$, exact OT $0.006$,
Theorem~\ref{thm:nocrossing}).

\section{Discussion and Conclusion}
\label{sec:limitations}

\paragraph{Which variant to use.}
Exact Hungarian assignment suits batches of a few hundred.  At $B{=}512$ it lowers $S^2$ throughput from $162$ to $31$ it/s, $3$--$4$
extra minutes per run (Appendix~\ref{app:expdetails}).  Sinkhorn
($\gO(KB^2)$) is the fallback when assignment dominates, at a higher final
loss ($0.043$ vs.\ $0.006$ on $S^2$).  On meshes, RO-CFM with simulated paths gives the best samples while the
solver is stable, leading on the donut from $27$\,s to $12$\,min.  RO-CFM
with chords removes the sequential solve, fitting when that solve is the
bottleneck or fails (E8), at a cost in sample quality (ambient $W_1@50$
$0.213$ vs.\ $0.069$ on fire; Appendix~\ref{app:postsub}).

\paragraph{Limitations.}
The cross-batch floor scales as $B^{-\Theta(1/d)}$: NFE still halves on
$\mathbb T^{16}$ but ties on $\mathbb T^{32}$ (Appendix~\ref{app:postsub}).  Cut-locus exposure is geometry-specific:
spheres concentrate away from the antipode, while the near-cut mass
$1-0.9^d$ of $\mathbb T^d$ grows with $d$ (Appendix~\ref{app:dsweep}).
Forced cut-locus transport calls for stochastic mixtures
\citep{jo2024riemannian}, as in Proposition~\ref{prop:otcut}(iii).  Under RO-CFM, chords keep $11\%$ (donut) and $24\%$ (bunny) face-scale
jumps ($32\%$ on the donut at $k{=}160$).  Repairing detected jumps with short
simulated segments is future work.

\paragraph{Conclusion.}
Optimizing RFM's two defaults, coupling and path family, resolves distinct
bottlenecks on smooth spaces and meshes.  On smooth manifolds, optimal geodesic coupling zeroes the per-batch and
population floor, evacuates the cut locus on compact spaces, and gives exact
exponential-map Euler steps for population Monge plans.  Empirically,
RO-CFM reaches converged quality in $2$--$8$ steps vs.\ $12$--$20$ for
RFM.  On meshes, spectral chords remove RFM's sequential solve ($13\times$
faster, zero non-finite steps on the land mesh).  Embedding-space OT cuts
medial-axis teleports from $94\%$ to $11\%$ and shrinks the defect
$12\times$, making chords viable.

\section*{Acknowledgments}
This work was supported by the Chengdu Science and Technology
Bureau Project (Grant No.~\mbox{2025-YF05-00391-SN}), the Chengdu
Qinggong Polytechnic University Project (Grant No.~2024fzzk01),
and the Sichuan Provincial Department of Culture and Tourism
(Grant No.~2025SYSZD05).

The authors used generative AI tools (Claude Code) to polish the
human-written manuscript, help verify the mathematical proofs, and assist
with part of the analysis code. The authors take full responsibility for
all content.

\bibliography{refs}

\begin{thebibliography}{37}
\providecommand{\natexlab}[1]{#1}

\bibitem[{Absil and Malick(2012)}]{absil2012projection}
Absil, P.-A.; and Malick, J. 2012.
\newblock Projection-like Retractions on Matrix Manifolds.
\newblock \emph{SIAM Journal on Optimization}, 22(1): 135--158.

\bibitem[{Albergo, Boffi, and Vanden-Eijnden(2025)}]{albergo2023stochastic}
Albergo, M.; Boffi, N.~M.; and Vanden-Eijnden, E. 2025.
\newblock Stochastic Interpolants: A Unifying Framework for Flows and
  Diffusions.
\newblock \emph{Journal of Machine Learning Research}, 26(209): 1--80.

\bibitem[{Ben-Hamu et~al.(2022)Ben-Hamu, Cohen, Bose, Amos, Nickel, Grover,
  Chen, and Lipman}]{benhamu2022matching}
Ben-Hamu, H.; Cohen, S.; Bose, J.; Amos, B.; Nickel, M.; Grover, A.; Chen, R.
  T.~Q.; and Lipman, Y. 2022.
\newblock Matching Normalizing Flows and Probability Paths on Manifolds.
\newblock In \emph{International Conference on Machine Learning (ICML)}, volume
  162, 1749--1763.

\bibitem[{B{\'e}rard, Besson, and Gallot(1994)}]{berard1994embedding}
B{\'e}rard, P.; Besson, G.; and Gallot, S. 1994.
\newblock Embedding {R}iemannian Manifolds by Their Heat Kernel.
\newblock \emph{Geometric \& Functional Analysis (GAFA)}, 4(4): 373--398.

\bibitem[{Bishop(1977)}]{bishop1977cut}
Bishop, R.~L. 1977.
\newblock Decomposition of Cut Loci.
\newblock \emph{Proceedings of the American Mathematical Society}, 65(1):
  133--136.

\bibitem[{Bo{\"i}t{\'e}, Delon, and Nadjahi(2026)}]{boite2026expected}
Bo{\"i}t{\'e}, S.; Delon, J.; and Nadjahi, K. 2026.
\newblock Expected Batch Optimal Transport Plans and Consequences for Flow
  Matching.
\newblock In \emph{Advances in Neural Information Processing Systems
  (NeurIPS)}.
\newblock ArXiv:2605.12174.

\bibitem[{Bose et~al.(2024)Bose, Akhound-Sadegh, Huguet, Fatras, Rector-Brooks,
  Liu, Nica, Korablyov, Bronstein, and Tong}]{bose2024se3}
Bose, A.~J.; Akhound-Sadegh, T.; Huguet, G.; Fatras, K.; Rector-Brooks, J.;
  Liu, C.-H.; Nica, A.~C.; Korablyov, M.; Bronstein, M.; and Tong, A. 2024.
\newblock {SE(3)}-Stochastic Flow Matching for Protein Backbone Generation.
\newblock In \emph{International Conference on Learning Representations
  (ICLR)}, 22590--22621.

\bibitem[{Braun et~al.(2024)Braun, Jaquier, Rozo, and
  Asfour}]{braun2024riemannian}
Braun, M.; Jaquier, N.; Rozo, L.; and Asfour, T. 2024.
\newblock Riemannian Flow Matching Policy for Robot Motion Learning.
\newblock In \emph{IEEE/RSJ International Conference on Intelligent Robots and
  Systems (IROS)}, 5144--5151.

\bibitem[{Chen and Lipman(2024)}]{chen2024flow}
Chen, R. T.~Q.; and Lipman, Y. 2024.
\newblock Flow Matching on General Geometries.
\newblock In \emph{International Conference on Learning Representations
  (ICLR)}, 47922--47945.

\bibitem[{Cheng et~al.(2025{\natexlab{a}})Cheng, Lo, Lee, Miret, and
  Aspuru-Guzik}]{cheng2025stiefel}
Cheng, A.; Lo, A.; Lee, K. L.~K.; Miret, S.; and Aspuru-Guzik, A.
  2025{\natexlab{a}}.
\newblock Stiefel Flow Matching for Moment-Constrained Structure Elucidation.
\newblock In \emph{International Conference on Learning Representations
  (ICLR)}, 21025--21055.

\bibitem[{Cheng et~al.(2024)Cheng, Li, Peng, and Liu}]{cheng2024categorical}
Cheng, C.; Li, J.; Peng, J.; and Liu, G. 2024.
\newblock Categorical Flow Matching on Statistical Manifolds.
\newblock In \emph{Advances in Neural Information Processing Systems
  (NeurIPS)}, volume~37, 54787--54819.

\bibitem[{Cheng et~al.(2025{\natexlab{b}})Cheng, Wang, Chen, Zhou, Zheng, and
  Liu}]{cheng2025riemannian}
Cheng, C.; Wang, Y.; Chen, Y.; Zhou, X.; Zheng, N.; and Liu, G.
  2025{\natexlab{b}}.
\newblock Riemannian Consistency Model.
\newblock In \emph{Advances in Neural Information Processing Systems
  (NeurIPS)}, volume~38, 80745--80775.

\bibitem[{Coifman and Lafon(2006)}]{coifman2006diffusion}
Coifman, R.~R.; and Lafon, S. 2006.
\newblock Diffusion Maps.
\newblock \emph{Applied and Computational Harmonic Analysis}, 21(1): 5--30.

\bibitem[{Cordero-Erausquin, McCann, and
  Schmuckenschl{\"a}ger(2001)}]{cordero2001riemannian}
Cordero-Erausquin, D.; McCann, R.~J.; and Schmuckenschl{\"a}ger, M. 2001.
\newblock A {R}iemannian Interpolation Inequality {\`a} la {B}orell, {B}rascamp
  and {L}ieb.
\newblock \emph{Inventiones Mathematicae}, 146(2): 219--257.

\bibitem[{Davis et~al.(2024)Davis, Kessler, Petrache, Ceylan, Bronstein, and
  Bose}]{davis2024fisher}
Davis, O.; Kessler, S.; Petrache, M.; Ceylan, {\.I}.~{\.I}.; Bronstein, M.; and
  Bose, A.~J. 2024.
\newblock Fisher Flow Matching for Generative Modeling over Discrete Data.
\newblock In \emph{Advances in Neural Information Processing Systems
  (NeurIPS)}, volume~37, 139054--139084.

\bibitem[{De~Bortoli et~al.(2022)De~Bortoli, Mathieu, Hutchinson, Thornton,
  Teh, and Doucet}]{debortoli2022riemannian}
De~Bortoli, V.; Mathieu, E.; Hutchinson, M.; Thornton, J.; Teh, Y.~W.; and
  Doucet, A. 2022.
\newblock Riemannian Score-Based Generative Modelling.
\newblock In \emph{Advances in Neural Information Processing Systems
  (NeurIPS)}, volume~35, 2406--2422.

\bibitem[{Dorobantu, Borcherds, and Yue(2023)}]{rowbottom2023conformal}
Dorobantu, V.; Borcherds, C.; and Yue, Y. 2023.
\newblock Conformal Generative Modeling on Triangulated Surfaces.
\newblock \emph{arXiv preprint arXiv:2303.10251}.

\bibitem[{Elhag et~al.(2024)Elhag, Wang, Susskind, and
  Bautista}]{elhag2024manifold}
Elhag, A.~A.; Wang, Y.; Susskind, J.~M.; and Bautista, M.~A. 2024.
\newblock Manifold Diffusion Fields.
\newblock In \emph{International Conference on Learning Representations
  (ICLR)}, 50072--50096.

\bibitem[{Fatras et~al.(2020)Fatras, Zine, Flamary, Gribonval, and
  Courty}]{fatras2020learning}
Fatras, K.; Zine, Y.; Flamary, R.; Gribonval, R.; and Courty, N. 2020.
\newblock Learning with Minibatch {W}asserstein: Asymptotic and Gradient
  Properties.
\newblock In \emph{International Conference on Artificial Intelligence and
  Statistics (AISTATS)}, volume 108, 2131--2141.

\bibitem[{Fournier and Guillin(2015)}]{fournier2015rate}
Fournier, N.; and Guillin, A. 2015.
\newblock On the Rate of Convergence in {W}asserstein Distance of the Empirical
  Measure.
\newblock \emph{Probability Theory and Related Fields}, 162(3--4): 707--738.

\bibitem[{Huang et~al.(2022)Huang, Aghajohari, Bose, Panangaden, and
  Courville}]{huang2022riemannian}
Huang, C.-W.; Aghajohari, M.; Bose, A.~J.; Panangaden, P.; and Courville, A.
  2022.
\newblock Riemannian Diffusion Models.
\newblock In \emph{Advances in Neural Information Processing Systems
  (NeurIPS)}, volume~35, 2750--2761.

\bibitem[{Huang et~al.(2025)Huang, Ruan, Zhang, and Zhang}]{sfmg2025spectral}
Huang, X.; Ruan, T.; Zhang, C.; and Zhang, S. 2025.
\newblock Graph Generation with Spectral Geodesic Flow Matching.
\newblock \emph{arXiv preprint arXiv:2510.02520}.

\bibitem[{Jo and Hwang(2024)}]{jo2024riemannian}
Jo, J.; and Hwang, S.~J. 2024.
\newblock Generative Modeling on Manifolds Through Mixture of Riemannian
  Diffusion Processes.
\newblock In \emph{International Conference on Machine Learning (ICML)}, volume
  235, 22348--22370.

\bibitem[{Kapu{\'s}niak et~al.(2024)Kapu{\'s}niak, Potaptchik, Reu, Zhang,
  Tong, Bronstein, Bose, and Di~Giovanni}]{kapusniak2024metric}
Kapu{\'s}niak, K.; Potaptchik, P.; Reu, T.; Zhang, L.; Tong, A.; Bronstein, M.;
  Bose, A.~J.; and Di~Giovanni, F. 2024.
\newblock Metric Flow Matching for Smooth Interpolations on the Data Manifold.
\newblock In \emph{Advances in Neural Information Processing Systems
  (NeurIPS)}, volume~37, 135011--135042.

\bibitem[{Klein, Kr{\"a}mer, and No{\'e}(2023)}]{klein2023equivariant}
Klein, L.; Kr{\"a}mer, A.; and No{\'e}, F. 2023.
\newblock Equivariant Flow Matching.
\newblock In \emph{Advances in Neural Information Processing Systems
  (NeurIPS)}, volume~36, 59886--59910.

\bibitem[{Lipman et~al.(2023)Lipman, Chen, Ben-Hamu, Nickel, and
  Le}]{lipman2023flow}
Lipman, Y.; Chen, R. T.~Q.; Ben-Hamu, H.; Nickel, M.; and Le, M. 2023.
\newblock Flow Matching for Generative Modeling.
\newblock In \emph{International Conference on Learning Representations
  (ICLR)}.

\bibitem[{Liu, Gong, and Liu(2023)}]{liu2023flow}
Liu, X.; Gong, C.; and Liu, Q. 2023.
\newblock Flow Straight and Fast: Learning to Generate and Transfer Data with
  Rectified Flow.
\newblock In \emph{International Conference on Learning Representations
  (ICLR)}.

\bibitem[{Lou et~al.(2020)Lou, Lim, Katsman, Huang, Jiang, Lim, and
  De~Sa}]{lou2020neural}
Lou, A.; Lim, D.; Katsman, I.; Huang, L.; Jiang, Q.; Lim, S.-N.; and De~Sa, C.
  2020.
\newblock Neural Manifold Ordinary Differential Equations.
\newblock In \emph{Advances in Neural Information Processing Systems
  (NeurIPS)}, volume~33, 17548--17558.

\bibitem[{Mathieu and Nickel(2020)}]{mathieu2020riemannian}
Mathieu, E.; and Nickel, M. 2020.
\newblock Riemannian Continuous Normalizing Flows.
\newblock In \emph{Advances in Neural Information Processing Systems
  (NeurIPS)}, volume~33, 2503--2515.

\bibitem[{McCann(2001)}]{mccann2001polar}
McCann, R.~J. 2001.
\newblock Polar Factorization of Maps on Riemannian Manifolds.
\newblock \emph{Geometric \& Functional Analysis (GAFA)}, 11(3): 589--608.

\bibitem[{Pooladian et~al.(2023)Pooladian, Ben-Hamu, Domingo-Enrich, Amos,
  Lipman, and Chen}]{pooladian2023multisample}
Pooladian, A.-A.; Ben-Hamu, H.; Domingo-Enrich, C.; Amos, B.; Lipman, Y.; and
  Chen, R. T.~Q. 2023.
\newblock Multisample Flow Matching: Straightening Flows with Minibatch
  Couplings.
\newblock In \emph{International Conference on Machine Learning (ICML)}, volume
  202, 28100--28127.

\bibitem[{Rozen et~al.(2021)Rozen, Grover, Nickel, and Lipman}]{rozen2021moser}
Rozen, N.; Grover, A.; Nickel, M.; and Lipman, Y. 2021.
\newblock Moser Flow: Divergence-Based Generative Modeling on Manifolds.
\newblock In \emph{Advances in Neural Information Processing Systems
  (NeurIPS)}, volume~34, 17669--17680.

\bibitem[{Sherry and Smets(2026)}]{sherry2025lie}
Sherry, F.~M.; and Smets, B. M.~N. 2026.
\newblock Flow Matching on Lie Groups.
\newblock In \emph{Geometric Science of Information (GSI 2025)}, volume 16033
  of \emph{Lecture Notes in Computer Science}, 54--62. Springer.

\bibitem[{Tong et~al.(2024)Tong, Fatras, Malkin, Huguet, Zhang, Rector-Brooks,
  Wolf, and Bengio}]{tong2024improving}
Tong, A.; Fatras, K.; Malkin, N.; Huguet, G.; Zhang, Y.; Rector-Brooks, J.;
  Wolf, G.; and Bengio, Y. 2024.
\newblock Improving and Generalizing Flow-Based Generative Models with
  Minibatch Optimal Transport.
\newblock \emph{Transactions on Machine Learning Research (TMLR)}.

\bibitem[{Villani(2009)}]{villani2009optimal}
Villani, C. 2009.
\newblock \emph{Optimal Transport: Old and New}, volume 338 of
  \emph{Grundlehren der mathematischen Wissenschaften}.
\newblock Springer.

\bibitem[{Woo et~al.(2026)Woo, Skreta, Park, Neklyudov, and
  Ahn}]{woo2026riemannian}
Woo, D.; Skreta, M.; Park, S.; Neklyudov, K.; and Ahn, S. 2026.
\newblock Riemannian MeanFlow.
\newblock In \emph{International Conference on Machine Learning (ICML)}, volume
  306, 135423--135467.

\bibitem[{Wu et~al.(2025)Wu, Chen, Zhou, Meng, Zhu, and Ma}]{zhu2025riemannian}
Wu, J.; Chen, B.; Zhou, Y.; Meng, Q.; Zhu, R.; and Ma, Z.-M. 2025.
\newblock Riemannian Neural Geodesic Interpolant.
\newblock \emph{arXiv preprint arXiv:2504.15736}.

\end{thebibliography}

\onecolumn
\renewcommand{\normalsize}{\fontsize{10.95}{13.6}\selectfont}\normalsize
\appendix
\setcounter{figure}{0}\setcounter{table}{0}\setcounter{algorithm}{0}
\renewcommand{\thefigure}{S\arabic{figure}}
\renewcommand{\thetable}{S\arabic{table}}
\renewcommand{\thealgorithm}{S\arabic{algorithm}}
\begin{center}{\Large\bfseries Technical Appendix}\end{center}
\section{Proof of Lemma~\ref{lem:marginalization} (marginalization)}
\label{app:marginalization}

Let $\xi\in C_c^\infty(\M)$.  Absolute continuity of $t\mapsto\psi_t$ and
$\E_\pi\!\int_0^1\|u_t\|\,dt<\infty$ justify differentiation under the
expectation (dominated convergence):
\[
\frac{d}{dt}\int_\M \xi\,dp_t
=\frac{d}{dt}\,\E_\pi\big[\xi(\psi_t)\big]
=\E_\pi\big[\langle\nabla\xi(\psi_t),u_t\rangle_{g}\big]
=\E_{x\sim p_t}\big[\langle\nabla\xi(x),\bar u_t(x)\rangle_{g}\big],
\]
where the last step is the tower property.  This is the distributional
continuity equation $\partial_t p_t+\operatorname{div}_g(p_t\bar u_t)=0$, with
endpoints $p_0,p_1$ given by the endpoint conditions of $\psi$.  For the
gradient identity, expand both objectives.  The cross terms agree because
\[
\E_\pi[\langle \vth(t,\psi_t),u_t\rangle]
=\E_{x\sim p_t}[\langle \vth(t,x),\bar u_t(x)\rangle],
\]
and the $\theta$-independent terms differ by a constant.

Measurability of geodesic paths requires a measurable selection of
minimizing geodesics.  Off the cut locus the selection is unique and smooth,
and every coupling we use charges the cut locus with probability zero.  For
$\pi_\perp$, the cut relation is symmetric ($x_1\in\Cut(x_0)$ iff
$x_0\in\Cut(x_1)$) and $\Cut(x_1)$ has volume measure zero, so absolute
continuity of the base $p_0$ suffices, even for empirical data laws $p_1$.
For $\pi^\star$, this is Proposition~\ref{prop:otcut}(i) in the compact case,
and on Hadamard manifolds the cut locus is empty.  For minibatch plans it
holds a.s., because every candidate pair $(x_0^i,x_1^j)$ contains an
absolutely continuous base draw and a batch exposes finitely many pairs.
\qed

\section{Minibatch marginals and the variance floor}
\label{app:floor}

\begin{proposition}[Minibatch couplings have exact marginals]
\label{prop:minibatch}
Let $\{x_0^i\}_{i\le B}\sim p_0^{\otimes B}$, $\{x_1^j\}_{j\le B}\sim
p_1^{\otimes B}$, and let $\sigma$ be any permutation of $[B]$, possibly
depending on both batches.  The pair law $\pi_B$ of $(x_0^i,x_1^{\sigma(i)})$
for uniform $i$, averaged over batches, lies in $\Pi(p_0,p_1)$.
\end{proposition}

\paragraph{Proof.}
Fix the two batches.  The empirical pair measure
\[
\frac1B\sum_i\delta_{(x_0^i,\,x_1^{\sigma(i)})}
\]
has row marginal $\frac1B\sum_i\delta_{x_0^i}$ and column marginal
$\frac1B\sum_j\delta_{x_1^j}$, because a permutation enumerates each batch
exactly once, \emph{regardless of how $\sigma$ depends on the data}.
Taking expectation over the i.i.d.\ batches yields marginals $p_0$ and $p_1$.
\qed

\paragraph{Theorem~\ref{thm:floor}.}
Fix $(t,x)$.  On the inner-product space $(T_x\M,g(x))$, for any
square-integrable random tangent vector $U$ and constant $v$,
$\E\|v-U\|^2=\|v-\E U\|^2+\E\|U-\E U\|^2$.  Apply conditionally on
$\psi_t=x$ with $U=u_t$, $v=\vth(t,x)$; integrate over $x\sim p_t$ and
$t\sim U[0,1]$; use the tower property to rewrite the outer expectation as
$\E_\pi$.  The infimum is attained iff $\vth=\bar u$ $p_t$-a.e.
\qed

\paragraph{Cost bound (Remark~\ref{rem:costbound}).}
$\operatorname{Var}(U\mid x)\le\E[\|U\|^2\mid x]$, and for constant-speed
geodesics $\|u_t\|_g=\dgeo(x_0,x_1)$ for a.e.\ $t$, so
$V(\pi)\le\E_\pi[\dgeo^2]$.  The right-hand side is linear in $\pi$, and its
minimum over $\Pi(p_0,p_1)$ is $W_2^2(p_0,p_1)$ by definition.
For premetric or chord paths, replace $\dgeo$ by the corresponding
path-speed envelope; the bound survives whenever
$\E_\pi\!\int_0^1\|u_t\|^2dt<\infty$.
\qed

\section{Proof of Theorem~\ref{thm:nocrossing}}
\label{app:nocrossing}

Let $(x_0,x_1),(x_0',x_1')\in\supp\pi^\star$ with constant-speed minimizing
geodesics $\gamma,\gamma':[0,1]\to\M$, speeds $a=\dgeo(x_0,x_1)$,
$b=\dgeo(x_0',x_1')$, and suppose $\gamma(t)=\gamma'(t)=x$ for some
$t\in(0,1)$.

\emph{Step 1 (swap inequality).}
$\dgeo(x_0,\gamma(t))=ta$ and $\dgeo(\gamma'(t),x_1')=(1{-}t)b$, so the
triangle inequality gives $\dgeo(x_0,x_1')\le ta+(1{-}t)b$ and symmetrically
$\dgeo(x_0',x_1)\le tb+(1{-}t)a$.  Squaring and summing,
\[
\dgeo(x_0,x_1')^2+\dgeo(x_0',x_1)^2
\le\big(t^2+(1{-}t)^2\big)(a^2+b^2)+4t(1{-}t)ab
= a^2+b^2-2t(1{-}t)(a-b)^2 .
\]

\emph{Step 2 (cyclical monotonicity).}
$\supp\pi^\star$ is $\dgeo^2$-cyclically monotone
\citep[Thm.~5.10]{villani2009optimal}, so
$\dgeo(x_0,x_1')^2+\dgeo(x_0',x_1)^2\ge a^2+b^2$.  Combining with Step~1
forces $a=b$ and equality in both triangle inequalities.

\emph{Step 3 (smooth junction forces equal velocities).}
Sub-arcs of minimizing geodesics are minimizing, so $\gamma|_{[0,t]}$ has length
$ta$ and $\gamma'|_{[t,1]}$ has length $(1{-}t)b=(1{-}t)a$.  Their concatenation
$\eta$ (from $x_0$ through $x$ to $x_1'$) has length
$ta+(1{-}t)a=\dgeo(x_0,x_1')$ by the Step-2 equality, so $\eta$ is a
\emph{globally minimizing} curve from $x_0$ to $x_1'$.  A globally minimizing
constant-speed curve is in particular locally minimizing, hence a geodesic on
its entire domain.  So $\eta$ is smooth at the interior
junction $x$, where a corner would admit a strictly shorter cut.  Smoothness at
$x$ equates the incoming and outgoing velocities,
$\dot\gamma(t)=\dot\eta(t)=\dot\gamma'(t)$.

Thus any two supported pairs whose geodesics meet at an interior time carry
equal velocities there, whether or not the pairs themselves coincide (they
may ride overlapping sub-arcs of one geodesic).  Hence $u_t$ is
$\pi^\star$-a.s.\ a measurable function of $(t,\psi_t)$, so
$\operatorname{Var}(u_t\mid\psi_t)=0$ for every $t\in(0,1)$, and
$V(\pi^\star)=0$.
\qed

\paragraph{Optimality is sufficient, not necessary.}
$\operatorname{Var}(u_t\mid\psi_t)=0$ means $u_t=\E[u_t\mid\psi_t]$ a.s., so
$V(\pi)=0$ holds exactly when, for a.e.\ $t\in(0,1)$, $u_t$ is $\pi$-a.s.\ a
function of $\psi_t$.  Theorem~\ref{thm:nocrossing} shows that
$\dgeo^2$-optimality implies this condition.  The converse fails.  Take
$p_0=p_1=\mathcal N(0,I_2)$ on $\R^2$ and couple $x_1=Rx_0$, where $R$ is the
rotation by $90^\circ$ and preserves $\mathcal N(0,I_2)$.  The straight paths
are $x_t=A_tx_0$ with $A_t=(1{-}t)I+tR$, and the velocity is $u_t=(R-I)x_0$.
Since $\det A_t=(1{-}t)^2+t^2>0$, the velocity $u_t=(R-I)A_t^{-1}x_t$ is a
deterministic function of $(t,x_t)$ for every $t$, so $V(\pi)=0$.  Yet this
coupling costs $\E\|Rx_0-x_0\|^2=4$, while the identity coupling costs $0$.
Optimality is the useful sufficient condition because an optimal plan can be
computed from samples, for any pair of marginals on any complete manifold.

\paragraph{Corollary~\ref{cor:euler}.}
Under the Monge hypothesis the conditional velocity at $t=0$ given
$\psi_0=x$ is the deterministic $\log_xT(x)$ ($\pi^\star$ is a map with a
$p_0$-a.e.\ unique minimizing geodesic), so $\bar u_0(x)=\dot\gamma_x(0)$
$p_0$-a.s.  At interior times Step~3 gives
$\bar u_t(\gamma(t))=\dot\gamma(t)$ along supported trajectories,
which are constant-speed geodesics.  The \emph{exponential-map} Euler update
$x\mapsto\exp_x(\Delta t\,\bar u_t(x))$ therefore reproduces
$\gamma(t{+}\Delta t)$ exactly for any $\Delta t$ from any evaluation time
$t\in[0,1)$.

\emph{Necessity of the Monge hypothesis.}  On $\M=\R$ take $p_0=\delta_0$,
$p_1=\tfrac12\delta_{-1}+\tfrac12\delta_{+1}$.  The unique coupling splits
the atom along $\gamma_\pm(t)=\pm t$; Theorem~\ref{thm:nocrossing}'s
interior-time conclusion holds (the trajectories are disjoint for $t>0$,
each with deterministic velocity) and $V(\pi^\star)=0$, but
$\bar u_0(0)=\tfrac12(-1)+\tfrac12(+1)=0$, so any deterministic update maps
$0\mapsto0$ and cannot realize $p_1$.  One-step exactness is a property of
\emph{Monge} optimal plans, not of optimal plans per se.  The experiments
satisfy the hypothesis (all bases are absolutely continuous).

The exactness statement concerns the exponential-map update applied to the
exact marginal field.  Our sampler, like the RFM code, uses projected Euler,
which replaces $\exp$ by the projection retraction.  This is a
\emph{second-order} retraction on a smooth embedded manifold
\citep{absil2012projection}, so each step differs from the exponential
update by $\gO(\Delta t^3)$, which accumulates to $\gO(\Delta t^2)$ over
$1/\Delta t$ steps.  This gap is asymptotically negligible against the
$\gO(\Delta t)$ \emph{global} Euler error of a \emph{curved} (non-geodesic)
marginal flow, the regime of the independent coupling.  The
$\gO(1/\mathrm{NFE})$ statement for non-geodesic marginal flows is the
standard global error analysis of retraction-based Euler with constant
$\sup_t\|D_t\bar u\|$.  For the learned field we measure the end-to-end
error directly (NFE and self-consistency sweeps).
\qed

\section{Proofs of Propositions~\ref{prop:cutlocus} and~\ref{prop:otcut}}
\label{app:cutlocus}

Smoothness off the cut locus is classical, and the cut locus is the closure of
the set of points joined to $x_0$ by at least two minimizing geodesics
\citep{bishop1977cut}.  At such multi-geodesic points any single-valued
selection of $\log_{x_0}$ necessarily jumps between branches, while at the
remaining cut points (first conjugate points) $d\exp_{x_0}$ degenerates
instead.  For the quantitative statement on $S^m$: fix $x_0$ and
$x_1=\exp_{x_0}(\dgeo\,e)$ with $|e|=1$, and perturb $x_1$ along a unit vector
$w\perp$ the geodesic at $x_1$.  Jacobi fields along the geodesic satisfy
$J(s)=\sin(s)\,E(s)$ in arclength $s$ with parallel $E$; the differential of
$\exp_{x_0}$ at radius $\dgeo$ in orthogonal directions has singular value
$\sin(\dgeo)/\dgeo$.  Hence the inverse map $x_1\mapsto\log_{x_0}x_1$ has
orthogonal sensitivity $\dgeo/\sin(\dgeo)$, which diverges as
$\dgeo\uparrow\pi$.  Since $\|u_t\|=\dgeo$ as well, targets near cut pairs are
simultaneously near-diameter in magnitude and arbitrarily endpoint-sensitive
in direction.  For the last claim: under $\pi_\perp=p_0\otimes p_1$ with
densities bounded below on neighborhoods realizing near-antipodal pairs,
$\Pb[\dgeo>\pi-\varepsilon]>0$ is constant in the batch size.
\qed

\paragraph{Proof of Proposition~\ref{prop:otcut}.}
\emph{(i)} is McCann's polar factorization on compact manifolds: for
absolutely continuous $p_0$ the $\dgeo^2$-optimal plan is unique and induced
by $T(x)=\exp_x(-\nabla\phi(x))$ with $\phi$ a $\dgeo^2/2$-concave potential,
and for $p_0$-a.e.\ $x$ the curve $t\mapsto\exp_x(-t\nabla\phi(x))$ is the
\emph{unique} minimizing geodesic from $x$ to $T(x)$, so $T(x)\notin\Cut(x)$
\citep{mccann2001polar,cordero2001riemannian}.  Hence
$\pi^\star=(\mathrm{id},T)_\#\,p_0$ assigns zero mass to
$\{(x_0,x_1):x_1\in\Cut(x_0)\}$.  On Hadamard manifolds ($\mathbb H^2$, SPD)
the cut locus is empty and the conclusion is immediate.
\emph{(ii)} is order-$2$ cyclical monotonicity: an assignment improvable by
swapping two pairs is not the Hungarian minimizer.  Near-diameter pairs, the
most expensive at cost ${\approx}\diam(\M)^2$, are removed whenever the
realized batch admits a strictly cheaper rematching, which depends on the
batch geometry.
\emph{(iii)} holds because every coupling in $\Pi(p_0,p_1)$ contains the
cut-locus transport that the marginals force.  We therefore report the
measured near-cut mass throughout.
\qed

\section{Straightness, not smoothness: the closed-form heat/score flow}
\label{sec:straightness}

Throughout, \emph{straightness} means vanishing covariant acceleration
$\|D_t\bar u\|$ of the \emph{marginal} ODE trajectories.  Its operational
proxy is the self-consistency error between few-step and fine-step samples
(E3).  Conditional geodesics are straight under \emph{every} coupling, and
the coupling decides whether their mixture-averaged marginal
characteristics are straight (Corollary~\ref{cor:euler}).  A chord's
Euclidean linearity in the embedding (Section~\ref{sec:chords}) is a
property of the \emph{construction}, not of the marginal flow.  Straightness
in this sense, not smoothness, governs few-step generation, so the
non-smoothness of geodesic supervision (Proposition~\ref{prop:cutlocus}) is
no liability once the coupling neutralizes the cut locus.

The sharpest smooth competitor is the \emph{deterministic heat/score
probability flow}.  Take $p_t = \mathrm{heat}_{s(t)}\!*\,p_1$ with
$s(1){=}0$.  Then $\partial_t p_t = \dot s(t)\,\Delta p_t$, and the
probability-flow velocity that transports $p_t$ is, in closed form, the
annealed score
\begin{equation}
\label{eq:score-flow}
v_t(x) = -\dot s(t)\,\nabla\log p_t(x).
\end{equation}
On the torus, heat-smoothing a wrapped Gaussian inflates its variance
$\sigma^2\mapsto\sigma^2+2s(t)$.  For wrapped-Gaussian-mixture targets,
$p_t$ and its score are therefore closed form, strictly positive, and
\emph{exact} at $t{=}1$.  Equation~\eqref{eq:score-flow} is then a
deterministic, simulation-free, everywhere-smooth generative flow that
needs \emph{no} network, started from its own base
$p_0=\mathrm{heat}_{s(0)}*p_1$ (large $s(0)$, near-uniform).  It has no cut
locus and no variance floor, yet it is \emph{strictly worse} for few-step
generation.

The reason is that smoothness and straightness differ.  The score flow is
mode-seeking: its trajectories curve with $\nabla\log p_t$, so Euler incurs
an $\gO(1/\mathrm{NFE})$ error.  The optimal-coupling flow is straight, with
vanishing discretization error (Corollary~\ref{cor:euler}).  On
$\mathbb T^2$ the score flow needs ${\approx}50$ Euler steps (${\approx}8$
with a tuned schedule), against $1$--$2$ for the trained OT flow
(Section~\ref{sec:straight}).  The design target is straightness, and
smoothness buys stiffness.  We expect the regimes to cross only where
transport is \emph{forced} through the cut locus
(Proposition~\ref{prop:otcut}(iii)), where stochastic mixtures
\citep{jo2024riemannian} help.  To our knowledge, this is the first explicit
account of the straightness/smoothness trade-off on manifolds.

\section{Chord constructions: proofs and the jump defect}
\label{app:chords}

\paragraph{Proposition~\ref{prop:chordvalid}.}
$\Phi$ is affine on each face with the vertex values as coefficients, so
$\Phi(\M)$ is a finite union of $2$-simplices embedded in
$\R^k$; the closest-point map onto a compact union of convex sets is
well-defined everywhere and single-valued off a Lebesgue-null set (the medial
axis).  If $\Phi$ is injective, $\dec\circ\Phi=\mathrm{id}$ on $\M$, giving
the endpoint conditions exactly.  Within a fixed face and active constraint
set, barycentric coordinates of the projection are affine in $c$, so
$t\mapsto x_t$ is piecewise affine, differentiable off finitely many $t$ per
pair.  On the event that the decoded chord is continuous, piecewise affine
$+$ continuous $\Rightarrow$ absolutely continuous, and
Lemma~\ref{lem:marginalization} applies verbatim (a.e.\ differentiability
alone would \emph{not} suffice: a path with jumps is a.e.\ differentiable,
yet its ordinary derivative misses the jump transport, which is the defect
quantified next).  On the donut, the measured round-trip,
endpoint, and tangency errors are $2.5{\times}10^{-7}$, $2.5{\times}10^{-7}$,
and $2.3{\times}10^{-6}$.

\paragraph{Proposition~\ref{prop:chordcost}.}
Each query evaluates, for all $F$ faces, a $2{\times}2$ Gram solve and clamped
barycentric projection in $\R^k$ ($\gO(Fk)$ flops, embarrassingly parallel),
then an argmin; forward-mode differentiation through the fixed-face projection
yields $u_t$ at the cost of one extra tangent evaluation.  A simulated
premetric path instead performs a sequence of solver steps, each containing a
closest-point query and a premetric-gradient evaluation.

\paragraph{Jump defect.}
Let $J$ be the event that $t\mapsto x_t$ has a discontinuity (chord crosses
the medial axis of $\Phi(\M)$).  On $J^c$ the computation of
Appendix~\ref{app:marginalization} is unchanged.  On $J$, write the (finitely
many) jump times $\tau_r$ with left/right limits $x_{\tau_r}^\pm$; repeating
the test-function computation yields
\[
\partial_t p_t+\operatorname{div}_g(p_t\bar u_t)
=\underbrace{\E_\pi\Big[\mathbf 1_J\sum_r
\big(\delta_{x_{\tau_r}^+}-\delta_{x_{\tau_r}^-}\big)\,\delta_{\tau_r}(dt)\Big]}_{\text{defect}},
\]
a signed measure whose total variation is at most
$2\,\E_\pi[\mathbf 1_J\,\#\{\tau_r\}]$ per unit time in the distributional
sense.  Under the generic single-crossing profile that we observe (one
nearest-face flip per long chord, see the closing paragraph of this
section), this bound is ${\approx}\,2\,\Pb_\pi[J]$.  The defect vanishes as
$\Pb_\pi[J]\to0$.  Minibatch OT reduces $\Pb_\pi[J]$ from $0.94$ to $0.11$ on
the donut by shortening chords in the very norm that determines
medial-axis crossings.  Proposition~\ref{prop:chordbound} converts the
defect into an endpoint guarantee, which we prove next.

\paragraph{Proof of Proposition~\ref{prop:chordbound} (endpoint bound).}
First, each path has a.s.\ finitely many discontinuities: for a fixed face,
$t\mapsto\mathrm{dist}^2(c_t,\text{face})$ with
$c_t=(1{-}t)\Phi(x_0)+t\,\Phi(x_1)$ is piecewise quadratic (the
active set of the constrained projection changes finitely often along a
line), so the argmin over the finitely many faces switches finitely often.
Let $\xi:\R^3\to\R$ be $1$-Lipschitz and let $\mathrm{Fl}_{t\to1}$ be the flow
of $v$, and set $f(t,x)=\xi(\mathrm{Fl}_{t\to1}(x))$.  Then $f$ satisfies the
transport equation $\partial_t f+\langle v,\nabla f\rangle=0$ and
$\mathrm{Lip}\,f(t,\cdot)\le e^{\int_t^1\mathrm{Lip}\,v(s,\cdot)\,ds}\le
e^{\Lambda}$ by Gr\"onwall (mollify $\xi$ if needed and pass to the
limit).  Between jumps $t\mapsto x_t$ is Lipschitz, so $t\mapsto f(t,x_t)$
is absolutely continuous with a.e.\ derivative
$\partial_t f(t,x_t)+\langle\nabla f(t,x_t),u_t\rangle$.  Summing the
increments over the jump partition,
\[
\xi(x_1)-f(0,x_0)
=\sum_r\big[f(\tau_r,x_{\tau_r}^+)-f(\tau_r,x_{\tau_r}^-)\big]
+\int_0^1\big(\partial_t f+\langle\nabla f,u_t\rangle\big)(t,x_t)\,dt .
\]
Take $\E_\pi$.  By the tower property,
$\E\langle\nabla f(t,x_t),u_t\rangle
=\E\langle\nabla f(t,x_t),\bar u_t(x_t)\rangle$, and
$\partial_t f=-\langle v,\nabla f\rangle$, so the time integral becomes
$\int_0^1\E\langle\nabla f(t,x_t),\,\bar u_t(x_t)-v(t,x_t)\rangle\,dt
\le e^{\Lambda}\int_0^1\E\|\bar u_t-v(t,\cdot)\|\,dt
\le e^{\Lambda}\big(\int_0^1\E\|\bar u_t-v\|^2 dt\big)^{1/2}$
(Cauchy--Schwarz in $dt\otimes p_t$).  The jump sum is bounded by
$e^{\Lambda}\,\E\sum_r|\Delta_r|$.  Finally
$\E\,f(0,x_0)=\E\,\xi(\mathrm{Fl}_{0\to1}(x_0))=\int\xi\,d\hat p_1$ and
$\E\,\xi(x_1)=\int\xi\,dp_1$; taking the supremum over $1$-Lipschitz
$\xi$ (Kantorovich--Rubinstein) gives the bound. \qed

\paragraph{Proof of Proposition~\ref{prop:chordbound} (teleport certificate).}
Here $\rho(h):=\min\{\|\Phi(x)-\Phi(y)\|:\ |x-y|\ge h\}$, and all norms, jump
sizes, and $W_1$ are ambient-Euclidean on $\R^3$ (geodesic $W_1$ is controlled
by the mesh's bi-Lipschitz constant times the ambient one).
At a discontinuity time $\tau$ the nearest-face assignment switches; by
continuity of the per-face distance functions, the left and right decoded
limits $x^\pm$ have embedded feet $q^\pm=\Phi(x^\pm)\in\Phi(\M)$ at \emph{equal}
distance to $c_\tau$, namely $\mathrm{dist}(c_\tau,\Phi(\M))$.  Hence
$\|q^+-q^-\|\le2\,\mathrm{dist}(c_\tau,\Phi(\M))\le
2\min(\tau,1-\tau)\,\ell\le\ell$, using that the endpoints
$\Phi(x_0),\Phi(x_1)$ lie on $\Phi(\M)$.  If $|x^+-x^-|\ge h$ then by definition
$\rho(h)\le\|\Phi(x^+)-\Phi(x^-)\|=\|q^+-q^-\|\le\ell$.  Positivity of
$\rho(h)$ follows from injectivity of $\Phi$ and compactness of
$\{(x,y):|x-y|\ge h\}$.  The probability bound is Markov's inequality
applied to $\ell^2$. \qed

\paragraph{A rigorous lower bound for the separation radius.}
Certifying $\ell<\rho(h)$ requires a \emph{lower} bound on $\rho(h)$: a
minimum over sampled point pairs restricts the feasible set and therefore
\emph{upper}-bounds $\rho(h)$, certifying nothing.  We exploit the PL
structure.  Subdivide every face $s$ times into $4^s$ congruent
sub-triangles ($\Phi$ is affine per face, so subdivided vertices embed
exactly).  For sub-triangles $S_a$ with 3D vertex sets $V_a$, 3D/embedded
centroids and radii $c^3_a,r^3_a$ and $c^e_a,r^e_a$ (radius $=$ max
vertex-to-centroid distance; a triangle lies in its centroid ball), define
\[
\rho_{\mathrm{lb}}(h)=\Big[\min\big\{\|c^e_a-c^e_b\|-r^e_a-r^e_b:\
\max_{u\in V_a,\,v\in V_b}|u-v|\ge h\big\}\Big]_+ .
\]
Then $\rho_{\mathrm{lb}}(h)\le\rho(h)$: any $x,y\in\M$ with $|x-y|\ge h$ lie
in sub-triangles whose vertex-max 3D distance is $\ge h$ (the maximum of the
convex function $|u-v|$ over the polytope $S_a\times S_b$ is attained at
vertices), so that pair of cells enters the minimum, and
$\|\Phi(x)-\Phi(y)\|\ge\|c^e_a-c^e_b\|-r^e_a-r^e_b$ because
$\Phi(x),\Phi(y)$ lie in the embedded centroid balls.  The bound converges:
$\rho_{\mathrm{lb}}(h)\ge\rho(h-4\max_ar^3_a)-4\max_ar^e_a$, both
resolution terms halving per subdivision level.  We evaluate it exhaustively
over all cell pairs in float64 (distances are $\gO(1)$, so rounding
$\sim\!10^{-15}$ is negligible), at subdivision levels that satisfy the
resolution guard $\max_a\mathrm{diam}\,S_a<\min(h)/2$.  The guard also
excludes same- and touching-cell pairs from the feasibility test.  We use
$s{=}4$ for the fixed-$k{=}40$ evaluation and the bunny $k$-sweep, and $s{=}3$ for the
donut $k$-sweep.  The sampled
minimum $\hat\rho$ is reported only as the other side of the bracket
$\rho_{\mathrm{lb}}\le\rho\le\hat\rho$.

\paragraph{Instantiation.}
We measure both inputs of the guarantee on $2{,}048$ pairs (path
resolution $100$, jump threshold $0.05$).  On the donut the defect input
$\E_\pi\sum_r|\Delta_r|$ falls from $1.31$ (independent) to $0.11$ under the OT coupling
($12\times$, bunny $1.05\to0.19$).  The separation radius of the
$40$-eigenfunction donut embedding is bracketed by
$\rho_{\mathrm{lb}}=0.027/\allowbreak 0.122/\allowbreak 0.263/\allowbreak 0.432$ and
$\hat\rho=0.049/\allowbreak 0.147/\allowbreak 0.287/\allowbreak 0.453$ at $h=0.05/0.15/0.3/0.5$ (subdivision
level $s{=}4$, $1{,}048{,}576$ cells of 3D diameter $\le0.011$).  The gap
between the two sides is the cell resolution, largest in relative terms at
the face scale, so the embedding is near-bi-Lipschitz at teleport scales.
Against the \emph{rigorous} bound, $48.8\%$ ($79.1\%$) of OT-coupled pairs
are certified free of jumps larger than $h{=}0.3$ ($0.5$), versus $1.3\%$
($3.3\%$) under the independent coupling.  The certificate registered zero
violations across all sampled pairs, as the proposition requires.  On the bunny both sides of the bracket are
near zero for $h\le0.3$ ($\rho_{\mathrm{lb}}=0/0/0.009$,
$\hat\rho\le0.027$), yet $\rho_{\mathrm{lb}}(0.5)=0.52$ ($73\%$ of OT pairs
certified at $h{=}0.5$).  The bunny embedding nearly self-intersects at the
face scale.  This \emph{explains} the larger residual jump fraction there
and makes $\rho(h)$ a computable design diagnostic: increase the number of
eigenfunctions until $\rho$ at the face scale is bounded away from zero.
The Gr\"onwall factor $e^{\Lambda}$ plays the same role as in standard
flow-matching error analyses.  It is not small, but it multiplies a defect
that the coupling makes small.

\paragraph{Scope of the endpoint bound.}
Proposition~\ref{prop:chordbound} assumes a time-dependent $C^1$ field
integrated exactly.  The learned mesh field is piecewise smooth (the
tangent projection switches across faces), the sampler is projected Euler,
and $\Lambda$ (a Lipschitz bound on the learned field) is not estimated.  We
therefore use the bound as a \emph{qualitative decomposition} that
identifies two levers, the regression fit and the teleport defect, and we
measure both directly: the defect falls $12\times$, and
Table~\ref{tab:mesh} reports the endpoint $W_1@50$.

\begin{figure}[h]
\centering
\includegraphics[width=\linewidth]{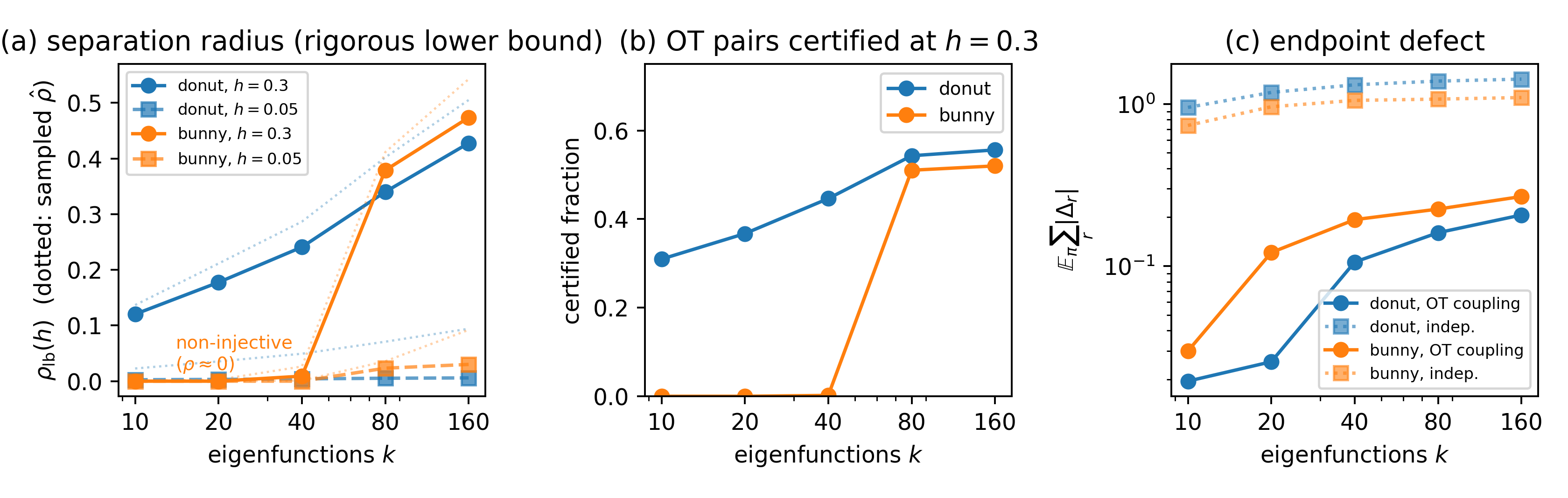}
\caption{\textbf{The embedding size $k$ trades certification against
defect.}  Chord-certificate sweep over the number of eigenfunctions on the
genus-$1$ donut and the bunny ($2{,}048$ pairs each, protocol as above).
\emph{Left:} the rigorous lower bound $\rho_{\mathrm{lb}}$ (solid/dashed,
with the sampled upper estimate $\hat\rho$ dotted) rises with $k$.  The
separation radius itself is monotone, because truncated embeddings are
nested in $k$ and embedded distances can only grow.  For small $k$ the bunny
embedding is measurably non-injective ($\rho\approx0$) at the face scale
($h{=}0.05$, about one mesh edge).  $h{=}0.3$ is the multi-face teleport
scale of the middle panel.  \emph{Middle:} the OT-coupled fraction certified
free of jumps larger than $h{=}0.3$ (against $\rho_{\mathrm{lb}}$) rises once
$\rho_{\mathrm{lb}}(0.3)$ clears zero.  \emph{Right:} embedded chords
lengthen with $k$, and the endpoint defect $\E_\pi\sum_r|\Delta_r|$ grows for
both couplings (log scale).  The OT coupling keeps it $4$--$49\times$ below independent pairing
at every $k$.}
\label{fig:ksweep}
\end{figure}

\paragraph{Choosing the embedding size $k$.}
Figure~\ref{fig:ksweep} sweeps the embedding size $k$ over
$\{10,\dots,160\}$ under the same protocol ($\rho_{\mathrm{lb}}$ at the
guard-satisfying subdivision: donut $s{=}3$, bunny $s{=}4$).  The
separation radius rises with $k$ on both meshes, and the sweep locates the
bunny's failure exactly.  At $k\le20$ even the sampled \emph{upper}
estimate $\hat\rho$ is $0$ at the face scale: two sampled points ${\ge}h$
apart coincide in $\R^k$, so the embedding is measurably non-injective, the
injectivity premise of Proposition~\ref{prop:chordvalid} fails, and the
certificate is vacuous.  At $k{=}80$ separation returns
($\rho_{\mathrm{lb}}(0.3){=}0.38$), and the OT-certified fraction at
$h{=}0.3$ rises from $0.2\%$ ($k{=}40$) to $51\%$.  On the other side of the
trade-off, larger $k$ lengthens embedded chords ($\E_\pi[\ell^2]$ under the OT coupling
grows $0.04\to0.25$ on the donut and $0.11\to0.38$ on the bunny) and with
them the defect ($0.02\to0.21$ and $0.03\to0.27$), although the OT defect
stays $4$--$49\times$ below the independent one at every $k$.  The
prescription is therefore two-sided: increase $k$ until $\rho$ at the face
scale is bounded away from zero, and not further.  All $10$ runs had zero
certificate violations.

\paragraph{Why long chords generically jump.}
For $x,y$ with $\tilde\dgeo(x,y)$ large, truncated eigenfunction coordinates
decorrelate ($\sum_i w(\lambda_i)^2\varphi_i(x)\varphi_i(y)\approx0$), so
$\Phi(x)\perp\Phi(y)$ approximately and the chord midpoint has norm
${\approx}\tfrac1{\sqrt2}\|\Phi(x)\|$ (equal-norm endpoints), bounded away from $\Phi(\M)$ in the direction
of either endpoint's neighborhood.  The nearest-face assignment transitions
between the two neighborhoods' Voronoi cells at a single interior crossing.
This is the observed ``sit--teleport--sit'' profile.

\section{Measurement notes}
\label{app:metrics}
Near-cut mass counts coupled pairs with $\dgeo(x_1,\Cut(x_0))<0.1\pi$.  On
$\mathbb T^d$ this is $\min_i(\pi-|z_i|)<0.1\pi$ over the wrapped coordinate
differences $z_i$.

\paragraph{Arc-length energy distance is degenerate on antipodally symmetric
laws.}  On $S^m$, if $X\sim\mu$ with $\mu$ invariant under the antipodal map,
then for every $y$, $\E\,\dgeo(X,y)=\pi/2$, since
$\dgeo(x,y)+\dgeo(-x,y)=\pi$.  Hence the arc-length energy distance between
\emph{any two} such laws vanishes identically: great-circle distance is not a
strictly negative-type metric.  Our antipodal $S^2$ target sits
in this degenerate family, where arc-length energy distance did not separate
a $1$-step sampler from a converged one.  We therefore
report geodesic $W_1$ by exact matching (a true metric, no negative-type
requirement) and chordal (extrinsic) energy distance, whose Euclidean
embedding guarantees strict negative type.

\paragraph{Nearest-neighbor floor estimator.}
$\widehat V$ averages, over query points and $t\in\{0.25,0.5,0.75\}$, the
variance of the $50$ nearest targets, measured in the manifold metric at
the query point.  This is the ambient trace-variance on the sphere, the flat
torus, and the mesh, and the affine-invariant (resp.\ conformal) norm on SPD
(resp.\ $\mathbb H^2$), matching the metric of the training loss.
Neighborhoods are found in a geometry-respecting embedding: the cosine and
sine of each angle on the torus, so that neighborhoods wrap, and ambient or
chart coordinates elsewhere.  Smooth field variation within neighborhoods
biases the estimator upward in both arms.  Because the OT arm's population
floor is zero (Theorem~\ref{thm:nocrossing}), its estimate is dominated by
this bias, so the reported ratios understate the population reduction.
This reading would fail only if the independent arm's bias exceeded the OT
arm's by the measured ratio itself, which its smoother marginal field makes
implausible.  A bandwidth sweep supports the reading.  Shrinking the
neighborhood from $100$ to $10$ neighbors (mean radii $0.12\to0.035$ on
$S^2$, $0.20\to0.061$ on $\mathbb T^2$, $0.048\to0.015$ on $\mathbb H^2$)
\emph{raises} the measured ratio monotonically, $73\to87\times$ ($S^2$),
$53\to62\times$ ($\mathbb T^2$), and $33\to46\times$ ($\mathbb H^2$), with
$\widehat V(\pi_B)$ falling toward its near-zero truth while
$\widehat V(\pi_\perp)$ barely moves.  We therefore read $\widehat V$ ratios
as order-of-magnitude statements, anchored by the exact limit
$V(\pi^\star)=0$.  The tabulated $50$-neighbor values are on the
conservative side of the sweep.

\section{Additional results and coupling ablations}
\label{app:ablations}

\begin{figure}[h]
\centering
\includegraphics[width=0.75\linewidth]{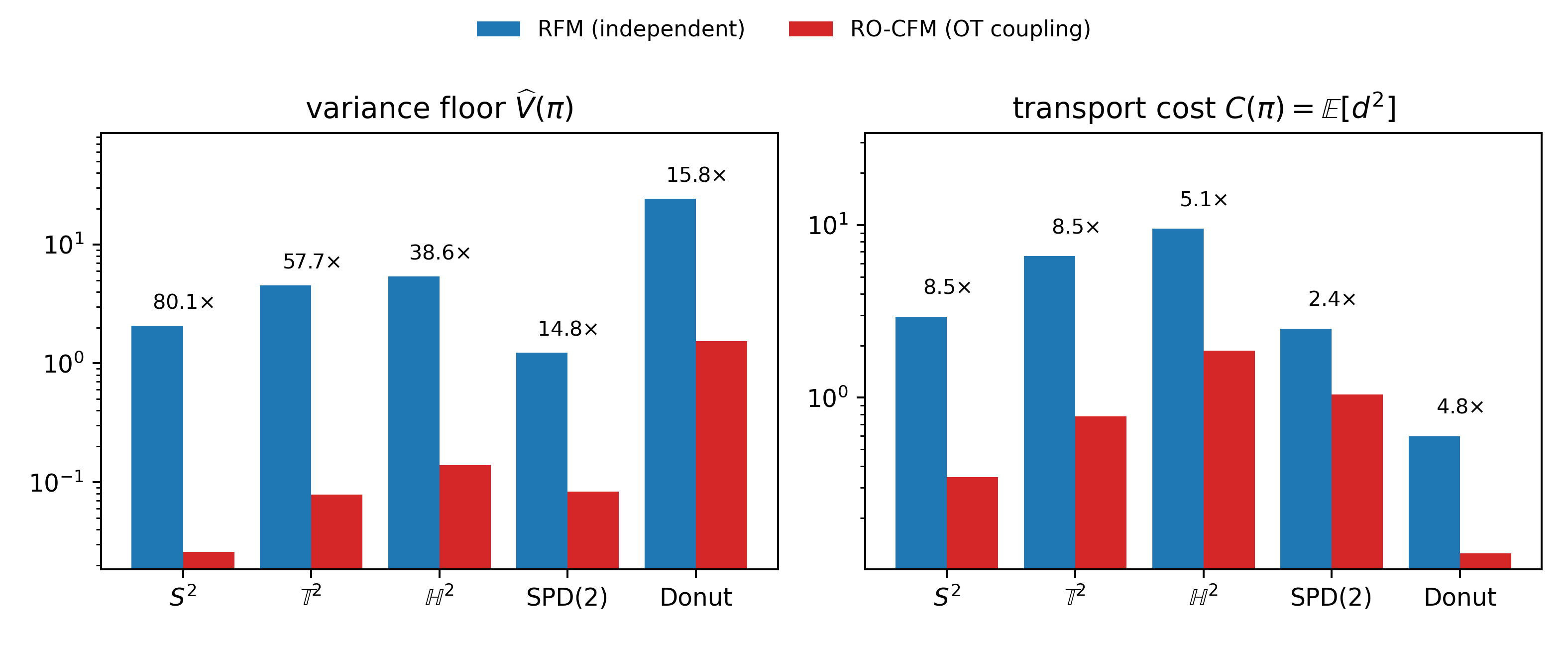}
\caption{\textbf{Optimal coupling collapses the variance floor
(log scale).}  Estimated floor $\widehat V(\pi)$ (left) and transport cost
$C(\pi)$ (right) for RFM (independent) and RO-CFM (OT coupling) on all five
geometries.  Annotations give
the reduction ratio.  $V$ falls far faster than $C$ (e.g.\ $80.1\times$ vs.\
$8.5\times$ on $S^2$, and $38.6\times$ vs.\ $5.1\times$ on the cut-locus-free
$\mathbb H^2$), as Theorem~\ref{thm:nocrossing} predicts
($V(\pi^\star){=}0$ while $C(\pi^\star){=}W_2^2{>}0$).}
\label{fig:varbars}
\end{figure}

\begin{figure}[h]
\centering
\includegraphics[width=0.32\linewidth]{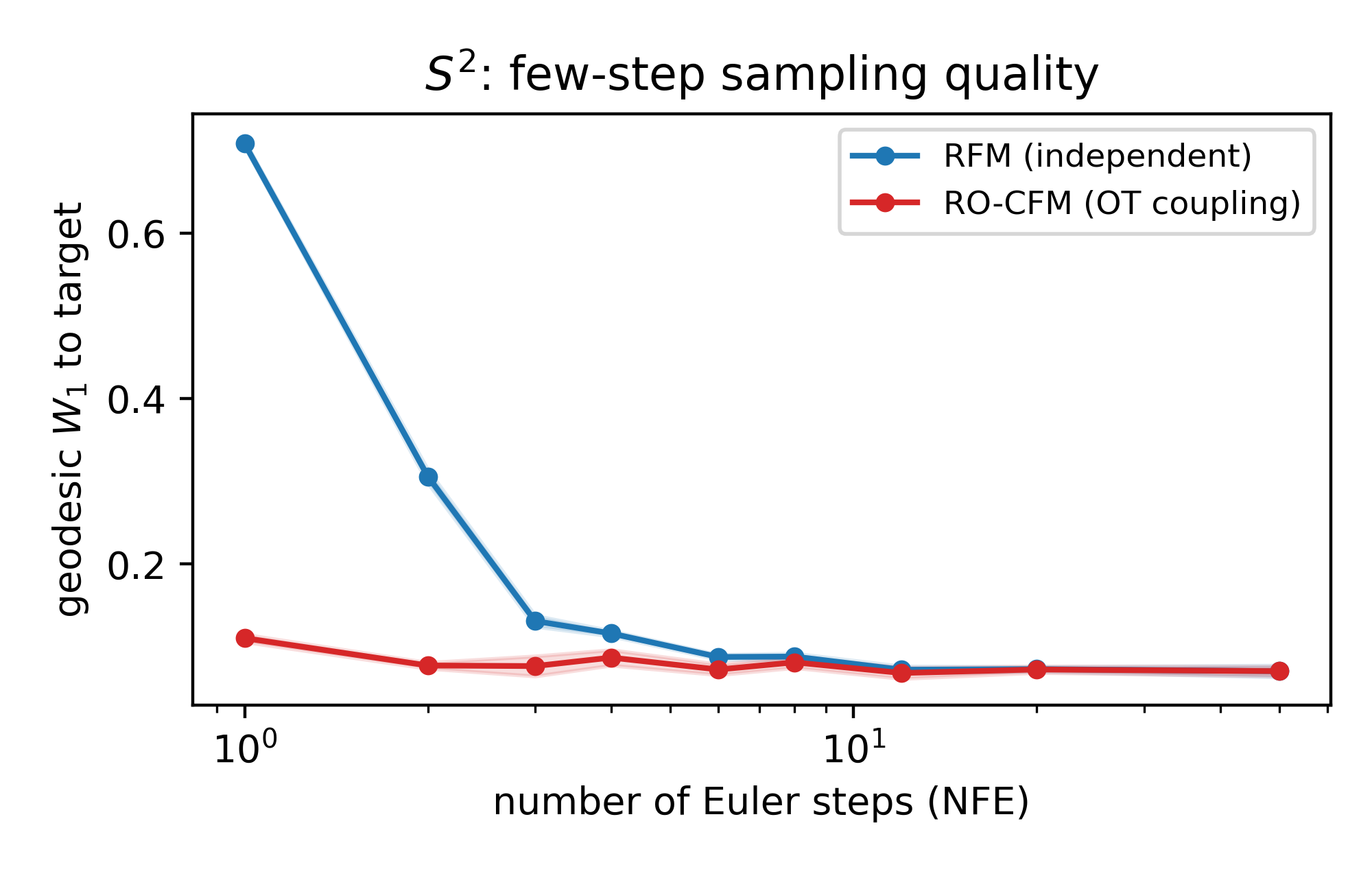}\hfill
\includegraphics[width=0.32\linewidth]{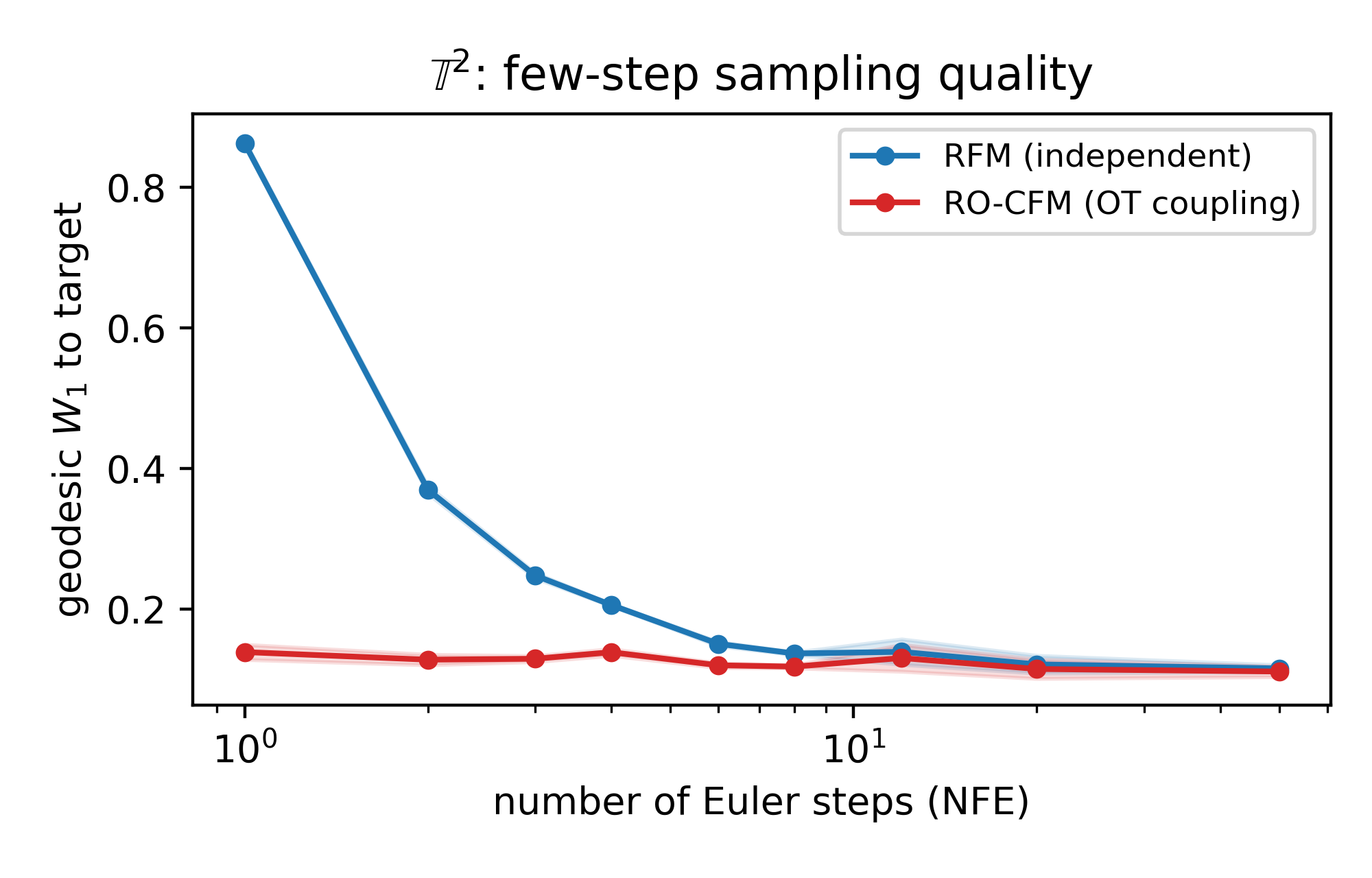}\hfill
\includegraphics[width=0.32\linewidth]{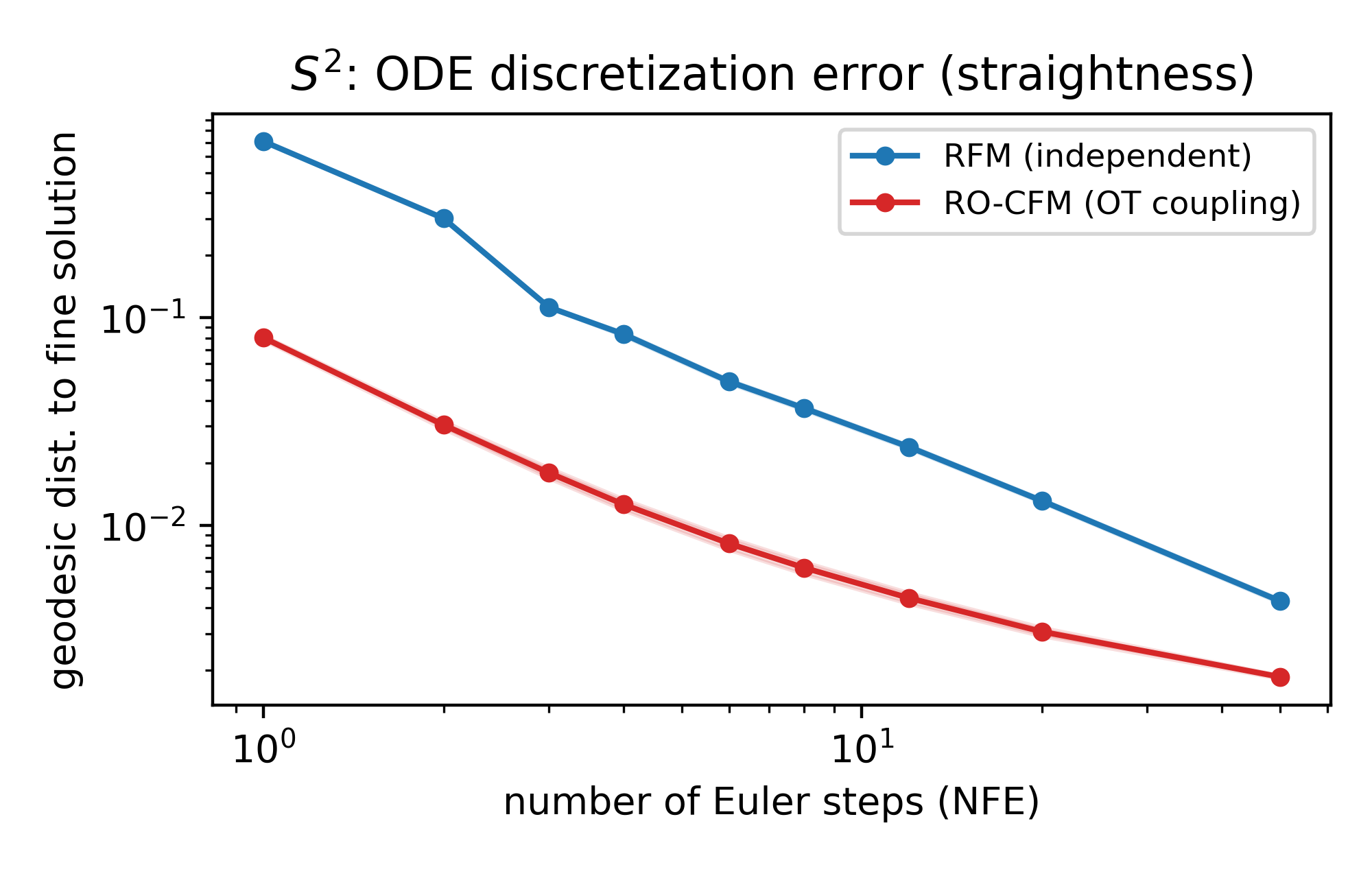}
\caption{\textbf{Few-step sampling.}  Geodesic $W_1$ vs.\ number of Euler steps
on $S^2$ (left) and $\mathbb T^2$ (middle).  At the shared threshold of
Table~\ref{tab:simple}, RO-CFM reaches converged quality at $\mathrm{NFE}{=}2$,
where independent coupling needs $12$--$20$.  Right: self-consistency error
between few-step and fine-step samples on $S^2$ (log-log), which isolates
trajectory straightness (an $8.8\times$ gap at $\mathrm{NFE}{=}1$).}
\label{fig:fewstep}
\end{figure}

\begin{figure}[h]
\centering
\includegraphics[width=0.55\linewidth]{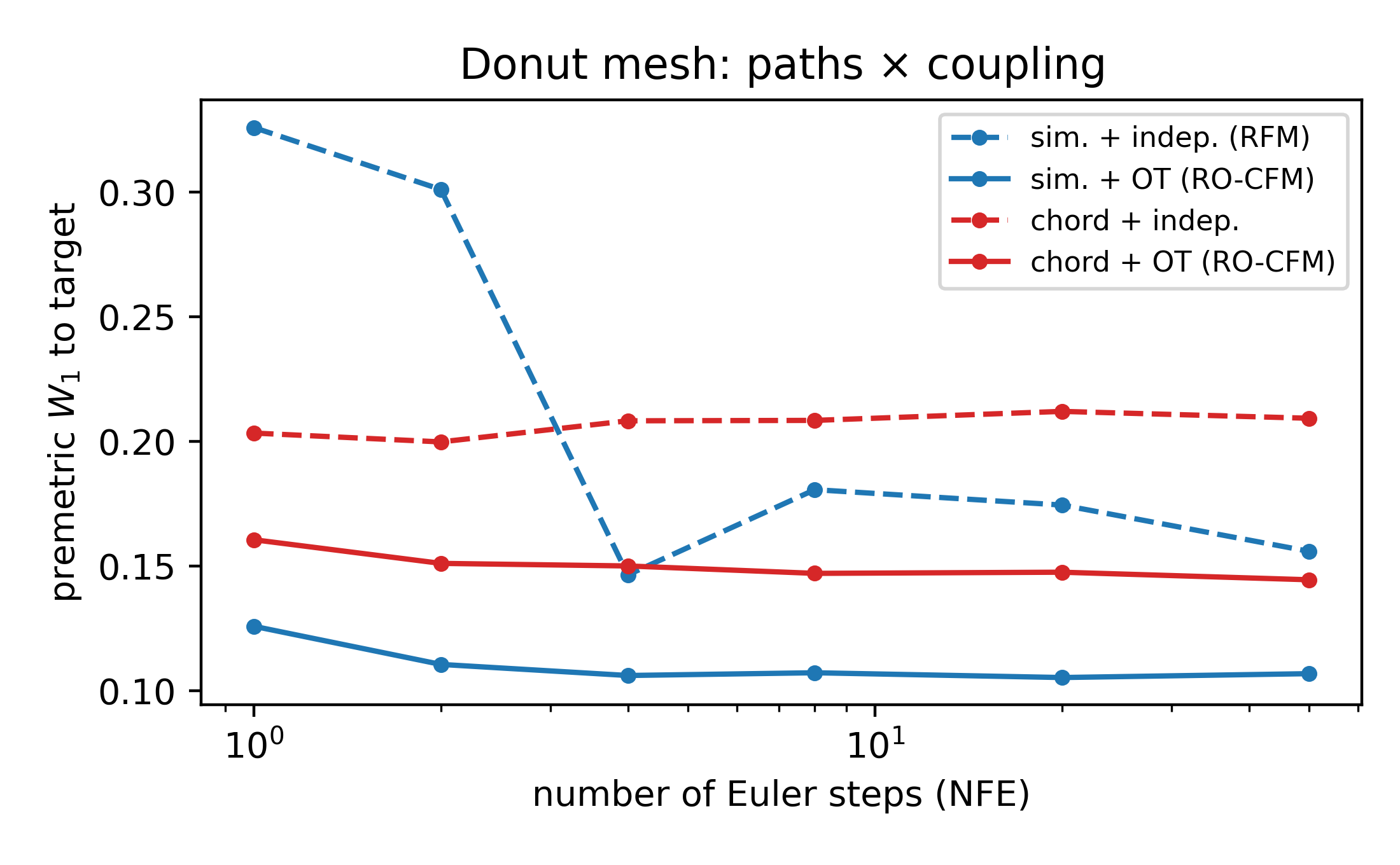}
\caption{\textbf{General geometry, four configurations.}  $W_1$ in the
spectral premetric (exact matching) vs.\
NFE on the donut mesh.  Optimal coupling (solid) dominates independent (dashed)
for both simulated (blue) and chord (red) paths.  Simulation-free chord+OT
matches the original RFM (sim.+independent) at $13\times$ lower training cost.}
\label{fig:mesh4way}
\end{figure}

\begin{figure}[h]
\centering
\includegraphics[width=0.95\linewidth]{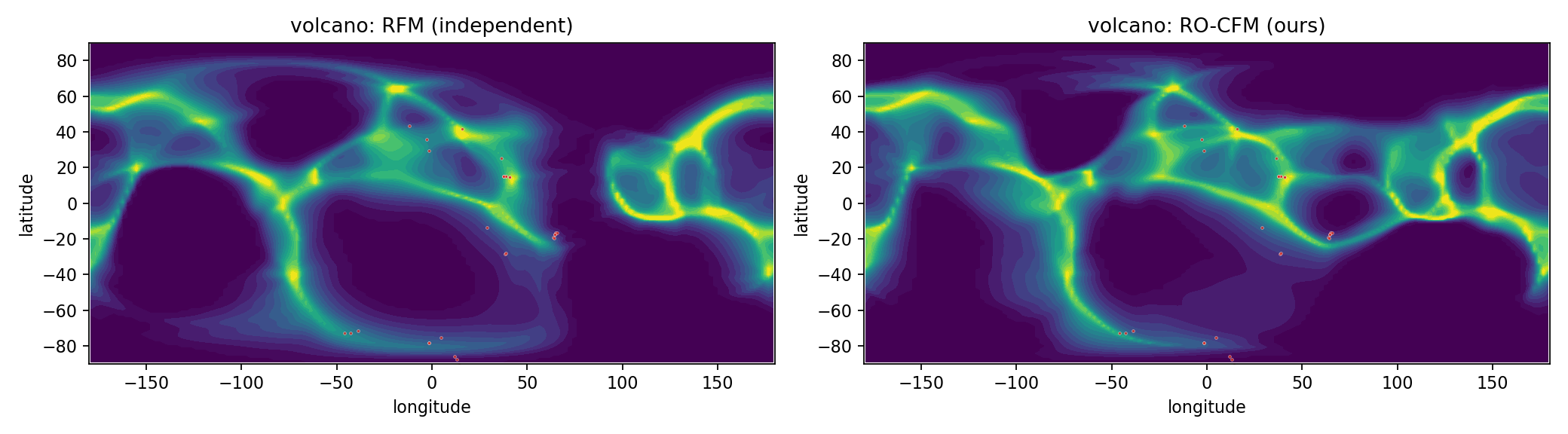}
\caption{Learned log-density on $S^2$ (volcano) with held-out events (red).
Both couplings capture the tectonic ridge structure, and RO-CFM (right) attains
better held-out likelihood (Table~\ref{tab:earth}).}
\label{fig:earth}
\end{figure}

\paragraph{Earth benchmarks per seed.}
Every seed improves with the OT coupling.  The per-seed $\Delta$ (RO-CFM
minus RFM) are $-0.64/-0.71/-0.62$ (volcano), $-0.18/-0.18/-0.16$
(earthquake), $-0.19/-0.16/-0.17$ (fire), and $-0.15/-0.13/-0.17$ (flood),
far more consistent than the standard deviations in Table~\ref{tab:earth}
suggest.

\paragraph{Coupling ablation on $S^2$.}
Table~\ref{tab:ablation} isolates the coupling choice on $S^2$ (vMF-4, $3$
seeds, otherwise identical to Table~\ref{tab:simple}).  The \emph{cut-locus
mask} pairs at random subject to forbidding $\dgeo>0.85\,\diam$ (Hungarian on
the indicator cost with random tie-breaks), so it avoids the cut locus without
minimizing any distance.  Its transport cost stays at the independent level,
and its near-cut mass is exactly zero.  The outcome splits cleanly along the
two mechanisms of Section~\ref{sec:theory}.  The mask alone recovers the
held-out-NLL gain of exact OT, because direction-unstable near-cut targets
are what damage likelihood (Proposition~\ref{prop:cutlocus}), while it
barely dents the floor ($0.673$ vs.\ independent $0.767$).  Couplings that
minimize cost collapse the floor (Sinkhorn $18\times$, exact OT
$124\times$), as Theorem~\ref{thm:nocrossing} predicts.  Entropic Sinkhorn
sits between independent and exact OT, consistent with its softening of the
assignment.  The per-seed \emph{paired} NLL deltas against independent show
that the mask improves every seed ($-0.012/-0.004/-0.006$ nats), as does RO-CFM
($-0.019/-0.002/-0.009$), while the mask-vs-RO-CFM differences are mixed in sign
($+0.007/-0.003/+0.002$).  With $3$ seeds the two are indistinguishable,
which is the ``recovers the NLL gain'' statement.  The effect is small
(about $0.01$ nats) but consistent across seeds.

\paragraph{Compute-matched mesh comparisons.}
Equal iterations conflate two budgets: the simulated recipe trains on all
$62B$ trajectory points per iteration, the chord recipe on $B$ i.i.d.\
samples.  Table~\ref{tab:computematch} separates them on the donut.
\emph{(i)~The $13\times$ speedup comes from the solver, not from the
supervision count.}  Cutting the simulated recipe to one network evaluation
per pair (sim-1t) raises throughput only from $4.0$ to $4.7$\,it/s, because
the sequential premetric solve dominates its cost.  \emph{(ii)~At equal
network evaluations,} sim-1t with the OT coupling reaches $W_1@50=0.121$
and chords with the OT coupling reach $0.145$, in $1/11$ of the wall-clock.
\emph{(iii)~At equal wall-clock, the coupling is the dominant quality
lever.}  In the chord+OT budget (${\approx}28$\,s, $113$ simulated
iterations), the original recipe (sim.+independent) reaches only $0.219$,
while sim.+OT reaches $0.127$.  Chord+OT thus matches the \emph{original}
RFM at $13\times$ less compute, and it removes the sequential solver from
target construction altogether.  Appendix~\ref{app:postsub} compares the two
path families at matched training time.

\begin{table}[h]
\centering
\caption{Compute-matched donut comparisons ($W_1@50$, $3$ seeds).
sim-1t $=$ full premetric solve, one random trajectory point per pair into
the network (equal network evaluations with chords).  Equal wall-clock $=$
$113$ simulated iterations, matching the chord RO-CFM training time in
Table~\ref{tab:mesh}.}
\label{tab:computematch}
\small
\begin{tabular}{lccc}
\toprule
budget / paths & indep.\ (RFM) & OT (RO-CFM) & it/s \\
\midrule
$1500$ it, sim (\emph{$62B$ evals/it}) & $0.156{\scriptstyle\pm0.009}$ & $\mathbf{0.107}{\scriptstyle\pm0.006}$ & $4.0$ \\
$1500$ it, sim-1t (\emph{$B$ evals/it}) & $0.142{\scriptstyle\pm0.011}$ & $0.121{\scriptstyle\pm0.004}$ & $4.7$ \\
$1500$ it, chord (\emph{$B$ evals/it}) & $0.209{\scriptstyle\pm0.009}$ & $0.145{\scriptstyle\pm0.008}$ & $53$--$68$ \\
equal wall-clock, sim ($113$ it) & $0.219{\scriptstyle\pm0.012}$ & $0.127{\scriptstyle\pm0.001}$ & $4.1$ \\
\bottomrule
\end{tabular}
\end{table}

\paragraph{Is the Riemannian cost necessary?}
Two ablations replace the assignment cost while keeping everything else
fixed.  \emph{Sphere (chordal vs.\ geodesic):} ambient-Euclidean distance on
$S^m$ is the chord $2\sin(\dgeo/2)$, strictly increasing in $\dgeo$, so the
two costs disagree only through the nonlinearity.  At $B{=}512$ their
assignments differ on ${\sim}4\%$ of rows, and all outcomes match (final
loss $0.0062$ vs.\ $0.006$, NLL $0.837{\scriptstyle\pm0.009}$ vs.\
$0.839{\scriptstyle\pm0.009}$, $\widehat V$ $0.026$ in both, near-cut mass
$0.00\%$ in both).  The mechanism the paper isolates is therefore
\emph{cost minimization}, not the particular monotone cost (the cut-locus
mask above shows that random admissible matching leaves the floor high).
\emph{Mesh (3D-ambient vs.\ embedding cost, chords):} on the donut, whose
embedding is near-bi-Lipschitz ($\rho_{\mathrm{lb}}\approx h$), the
mismatched 3D cost performs equivalently (jump fraction $0.109$ vs.\
$0.110$, $W_1@50$ $0.135{\scriptstyle\pm0.005}$ vs.\
$0.145{\scriptstyle\pm0.008}$), as geometric and embedded proximity
coincide there.  On the bunny, whose $k{=}40$ embedding nearly
self-intersects at the face scale, the mismatch costs a little (jump
fraction $0.261$ vs.\ $0.235$).  The embedding cost remains the canonical
choice.  It is the very premetric the paths follow, it is the quantity that
Proposition~\ref{prop:chordbound} bounds ($\E[\ell^2]$ is its objective),
and it is free (the eigenbasis is precomputed).

\begin{table}[h]
\centering
\caption{Coupling ablation on $S^2$ ($3$ seeds).  The cut-locus mask isolates
cut avoidance from cost minimization: it matches RO-CFM's NLL but not its floor.}
\label{tab:ablation}
\small
\begin{tabular}{lcc}
\toprule
coupling & final loss & test NLL \\
\midrule
independent (RFM) & $0.767{\scriptstyle\pm0.003}$ & $0.849{\scriptstyle\pm0.006}$ \\
cut-locus mask (random admissible) & $0.673{\scriptstyle\pm0.001}$ & $0.841{\scriptstyle\pm0.007}$ \\
Sinkhorn (entropic) & $0.043{\scriptstyle\pm0.000}$ & $0.840{\scriptstyle\pm0.009}$ \\
exact OT (RO-CFM) & $\mathbf{0.006}{\scriptstyle\pm0.000}$ & $0.839{\scriptstyle\pm0.009}$ \\
\bottomrule
\end{tabular}
\end{table}

\section{The land mesh: a real general-geometry benchmark}
\label{app:landmesh}

Fires and floods happen on land.  A sphere model wastes probability mass
over the oceans ($71\%$ of the area) and transports mass across seas,
whereas the correct support is the land surface, a mesh with a coastline
boundary and several connected components.  Construction: an icosphere
(five subdivisions, ${\sim}2^\circ$ faces) is masked by the Natural Earth
110m land polygons.  Single-face-wide chains and appendages below the
spectral resolution are eroded, because a truncated eigenbasis cannot
resolve them (their embedded triangles degenerate).  Components with fewer
than $20$ events are removed.  The fire mesh has $4{,}895$ faces in $5$
components, and the flood mesh $4{,}937$ faces in $7$ components.  Three
consequences of the disconnected support are handled exactly.

\emph{(i)}~A continuous flow cannot move mass between components, so the
\emph{base distribution carries the component masses} (exact training-split
frequencies, uniform in area within components).  Exact NLL is unaffected.
\emph{(ii)}~The coupling is solved \emph{per component}.  The base batch is
drawn conditionally on the data batch's component counts.  This preserves
the base marginal exactly, because those counts follow the multinomial law
that the base's component weights define.  The assignment is then solved
within each component, so cross-component pairs are structurally impossible.  A global assignment with penalized
cross-component cost would \emph{not} suffice: independently drawn batches
almost surely have mismatched per-component counts, which forces at least
$\tfrac12\sum_c|N_{0c}-N_{1c}|$ cross-component pairs.  Per-component
assignment roughly halves the chord training throughput ($30$--$35$ it/s
with the OT coupling, $62$--$64$ with independent pairing).
\emph{(iii)}~The eigenbasis is computed \emph{per component} (modes
allocated by area, at least four each, $68$ in total for fire and $76$ for
flood), and the chord decode is restricted to the endpoints' component,
since a single global truncated basis would leave small components
spectrally unresolved.

\begin{figure}[h]
\centering
\includegraphics[width=\linewidth]{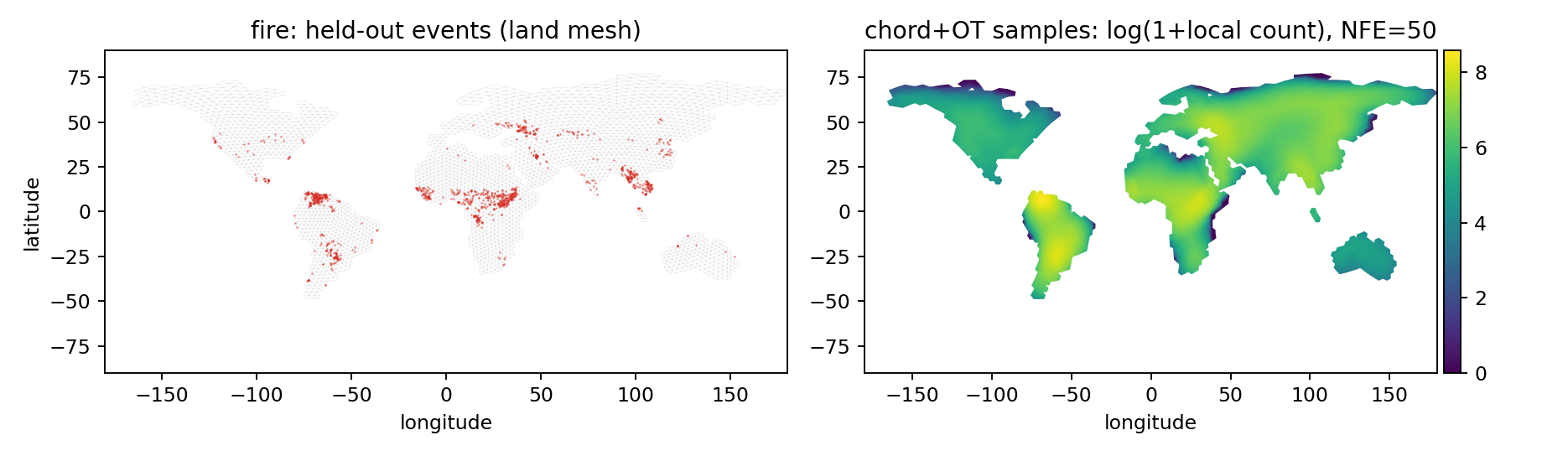}
\caption{\textbf{Fire on the land mesh.}  Held-out events (left) and the
empirical density of $60{,}000$ RO-CFM chord samples at $\mathrm{NFE}{=}50$
(right; vertex-kernel counts, radius $0.12$).  The support is exact by
construction: no sample lies over the ocean.  Forward sample counts avoid
backward NLL integration in unpopulated regions.}
\label{fig:landmesh}
\end{figure}

Event coverage after preprocessing is $95.8\%$ for fire ($532$ of
$12{,}809$ events lie on ocean pixels or eroded chains at this resolution)
and $83.5\%$ for flood.  The sphere baseline uses the same filtered events,
so the two geometries are compared on identical data.  Both NLLs are
densities with respect to the same two-dimensional surface measure.  The
mesh NLL uses the $1{,}000$-step projected-Euler product-manifold
integrator and the sphere NLL the adaptive solver, both exact up to
integration tolerance.  The held-out NLL of Table~\ref{tab:earth} is evaluated at test events
inside data-populated regions and is seed-stable there (seed-to-seed std
at most $0.09$ nats).  Full-domain density maps are instead rendered from
forward sample counts (Figure~\ref{fig:landmesh}).  The paired per-seed gains from RFM to RO-CFM are tighter
still: $0.67$/$0.81$/$0.71$ nats on fire and $0.39$/$0.40$/$0.39$ on flood.
The base's component weights are estimated from the training split only,
the same information every density model must extract, and the sphere
baseline learns its cross-ocean mass allocation through training.

\section{Dimension scaling of the finite-batch floor}
\label{app:dsweep}

\begin{figure}[h]
\centering
\includegraphics[width=0.6\linewidth]{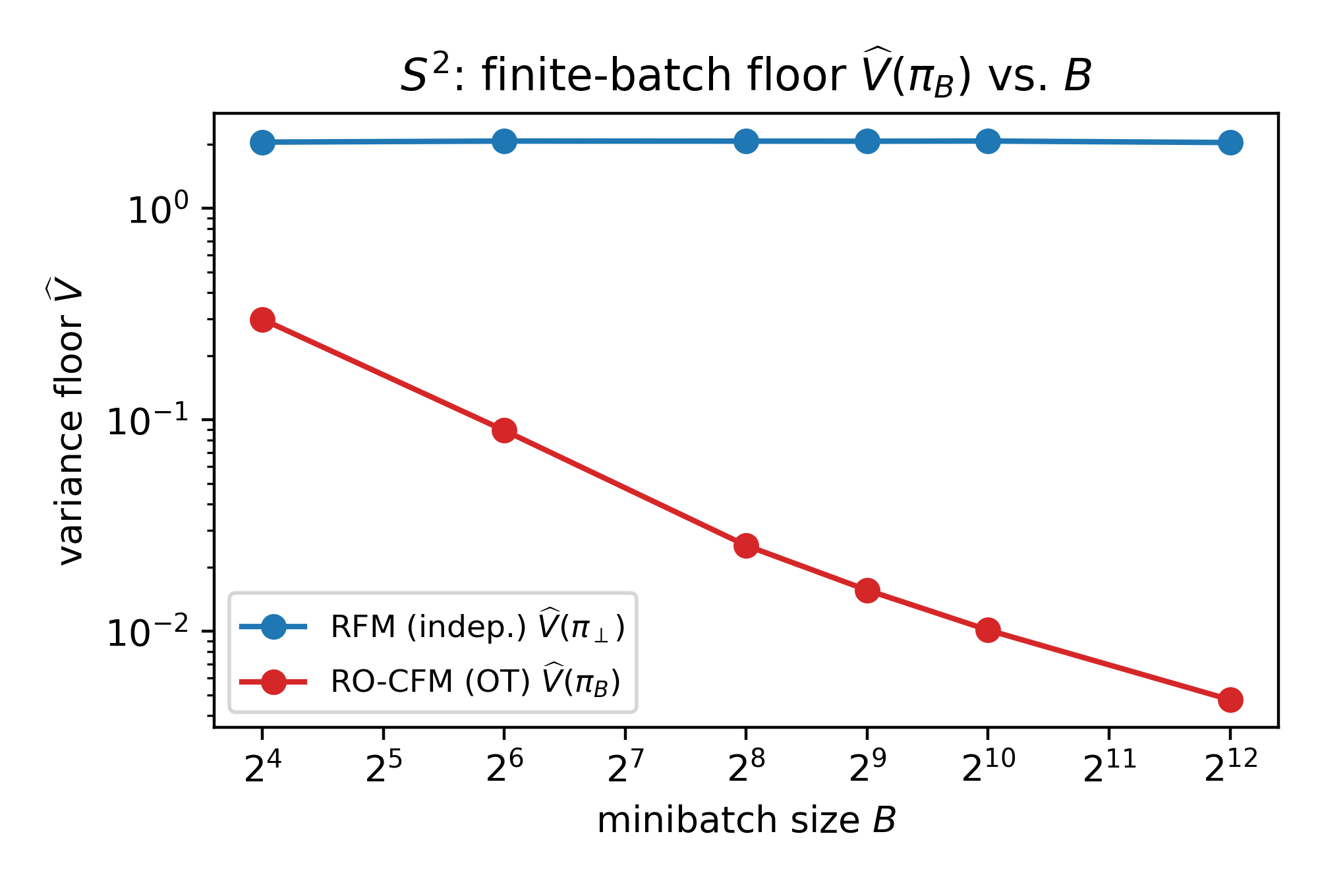}
\caption{The finite-batch floor $\widehat V(\pi_B)$ on $S^2$ decays toward
zero ($431\times$ at $B{=}4096$), consistent with $V(\pi^\star){=}0$
(Theorem~\ref{thm:nocrossing}).  The independent floor is flat.}
\label{fig:bsweep}
\end{figure}

\begin{figure}[h]
\centering
\includegraphics[width=\linewidth]{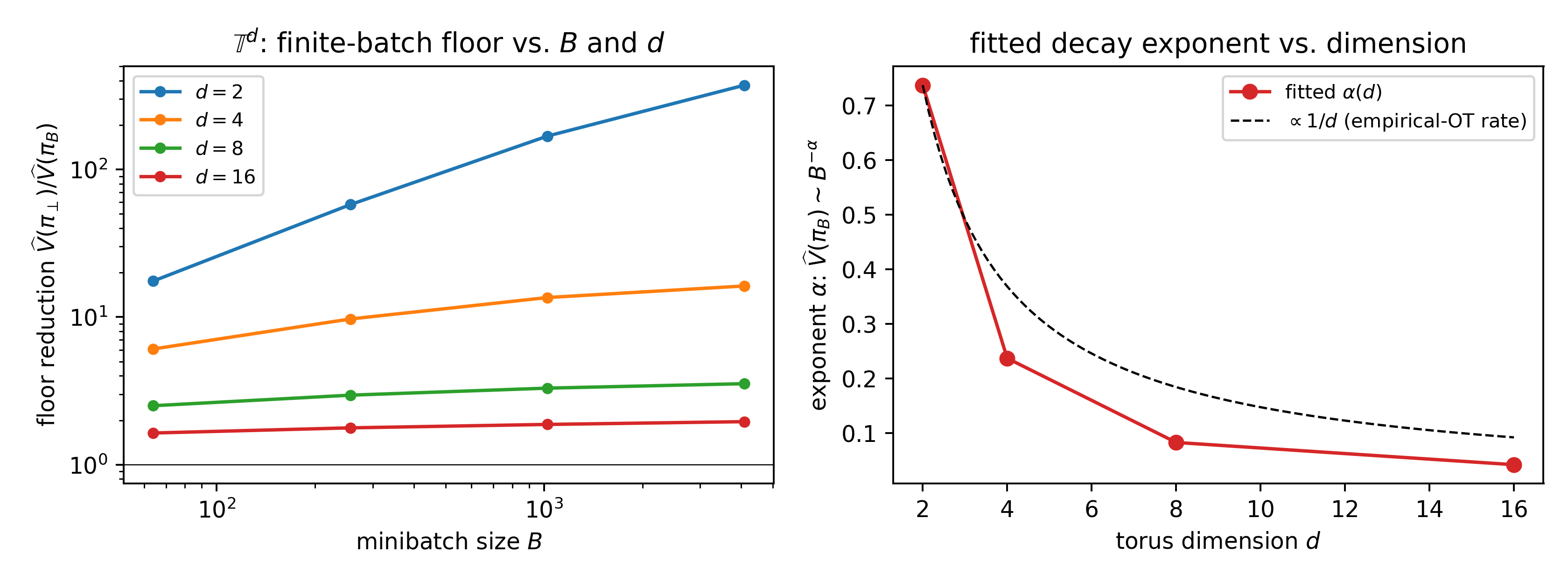}
\caption{\textbf{The finite-batch floor tracks the empirical-OT dimension
law.}  Flat tori $\mathbb T^d$ with $5$-mode wrapped-Gaussian mixtures.
\emph{Left:} estimated floor reduction
$\widehat V(\pi_\perp)/\widehat V(\pi_B)$ vs.\ batch size, one curve per
dimension.  \emph{Right:} fitted exponent of
$\widehat V(\pi_B)\propto B^{-\alpha(d)}$ against the $1/d$ family of
empirical-OT rates.}
\label{fig:dsweep}
\end{figure}

Theorem~\ref{thm:nocrossing} is dimension-free in the population limit, but
the minibatch plan inherits the dimension dependence of empirical optimal
transport.  Empirical measures converge in $W_2$ at rate $B^{-1/d}$ for
$d>4$ \citep{fournier2015rate}, and minibatch couplings inherit related
rates \citep{pooladian2023multisample,fatras2020learning}.  Concurrent work
formalizes the expected batch plan and derives semidiscrete rates in $\R^d$
\citep{boite2026expected}.  We probe this law empirically
(Figure~\ref{fig:dsweep}) on $\mathbb T^d$ with $d\in\{2,4,8,16\}$ and
$B\in\{64,\dots,4096\}$.  Fitting $\widehat V(\pi_B)\propto B^{-\alpha(d)}$
gives $\alpha=0.74/0.24/0.08/0.04$ at $d=2/4/8/16$.  This is the
$\alpha=\Theta(1/d)$ family ($\alpha\cdot d\approx0.7$--$1.5$), and the
nearest-neighbor estimator's own high-dimensional bias depresses the
largest-$d$ slopes.  At $B{=}256$ the floor reduction is
$58\times/9.7\times/3.0\times/1.8\times$.  Holding a target reduction $R$
fixed requires $B\gtrsim R^{1/\alpha(d)}=R^{\Theta(d)}$, and the sweep
provides the constants.  Training on $\mathbb T^8$ ($3$ seeds, $B{=}512$,
budget as in Table~\ref{tab:simple}) follows the trend.  The converged loss
drops $6.1\times$ ($0.187{\scriptstyle\pm0.001}\to
0.030{\scriptstyle\pm0.000}$), the held-out NLL improves by $0.10$ nats
($3.75\to3.65$, oracle $3.37$), and the median NFE to quality falls from
$6$ to $3$ at the shared threshold of Table~\ref{tab:simple} (from $6$ to
$4$ under the per-run rule, identical across seeds).  The benefits persist
at moderate dimension but narrow, as the fitted exponent predicts.

Cut-locus exposure changes with dimension in a geometry-specific way, and
it must be measured against the distance to the cut locus, not the
diameter.  On spheres, the mass near the antipode vanishes by concentration
of measure (the $\dgeo>0.9\pi$ cap mass decays geometrically in $d$).  On
product tori the cut locus of $x$ is the \emph{union} of the $d$ coordinate
loci $\{|z_i|{=}\pi\}$, so the independent near-cut mass is $1-0.9^d$.  This
gives $19\%$/$34\%$/$57\%$/$81\%$ at $d=2/4/8/16$ analytically, matching the
measured
$19.1\%$/\allowbreak$34.2\%$/\allowbreak$57.1\%$/\allowbreak$81.4\%$.  The
mass \emph{grows} with $d$, while RO-CFM at $B{=}256$ reduces it to
$0.00\%$/\allowbreak$0.04\%$/\allowbreak$3.8\%$/\allowbreak$27.5\%$, and
further with $B$ ($13.1\%$ at $d{=}16$, $B{=}4096$).  Two facts keep this
benign.  A branch flip perturbs only the flipped coordinate's target
component (by ${\le}2\pi$, against a total speed of order $\pi\sqrt{d/3}$),
and the flat-torus log map has bounded derivative within each branch.  There
is no conjugate blow-up analogous to the $\dgeo/\sin\dgeo$ divergence on
$S^m$ (Proposition~\ref{prop:cutlocus}), so the $\mathbb T^8$ training above
degrades gracefully despite majority near-cut exposure.  Our benchmarks, and
most common Riemannian data types (spheres, tori, $SO(3)$, SPD($2$),
surfaces), live at intrinsic dimension $2$--$3$, where the estimated floor
reduction is $1$--$2$ orders of magnitude at standard batch sizes.

\section{The RO-CFM training step}
\label{app:algorithm}

Algorithm~\ref{alg:rocfm} summarizes one training step with OT coupling and
spectral chords.  Nothing else in training, sampling, or likelihood
evaluation changes.

\begin{algorithm}[h]
\caption{RO-CFM with spectral chords (one training step)}
\label{alg:rocfm}
\begin{algorithmic}[1]
\Require batch $\{x_1^j\}_{j\le B}\sim$ data; base samples
$\{x_0^i\}_{i\le B}\sim p_0$; velocity net $\vth$
\State $C_{ij}\gets \dgeo^2(x_0^i,x_1^j)$ \hfill (geodesic, or $\|\Phi(x_0^i)-\Phi(x_1^j)\|^2$ on meshes)
\State $\sigma\gets\arg\min_{\sigma\in S_B}\sum_i C_{i\sigma(i)}$
\Comment{Hungarian; Sinkhorn ablation: sample $\sigma(i)$ from row $i$ of the entropic plan}
\State $t_i\sim U[0,1]$ i.i.d.
\State \textbf{simple $\M$:}\quad
$(x_{t_i},u_{t_i})\gets\mathrm{jvp}_{t}\,\exp_{x_0^i}\!\big(t\log_{x_0^i}x_1^{\sigma(i)}\big)$
\State \textbf{mesh $\M$:}\quad
$(x_{t_i},u_{t_i})\gets\mathrm{jvp}_{t}\,
\dec\!\big((1{-}t)\Phi(x_0^i)+t\,\Phi(x_1^{\sigma(i)})\big)$
\Comment{no ODE simulation}
\State take a gradient step on
$\frac1B\sum_i\|\vth(t_i,x_{t_i})-u_{t_i}\|^2_{g(x_{t_i})}$
\end{algorithmic}
\end{algorithm}

\section{Experimental details}
\label{app:expdetails}

\paragraph{Training.}
Table~\ref{tab:recipe} lists the recipe.  All experiments use $3$ seeds.

\begin{table}[h]
\centering
\caption{Training recipe.}
\label{tab:recipe}
\begin{tabular}{lll}
\toprule
 & simple manifolds, earth data & meshes \\
\midrule
network & \multicolumn{2}{l}{tangent-projected MLP, width $256$, $6$ layers, swish activation} \\
optimizer & \multicolumn{2}{l}{AdamW, learning rate $10^{-3}$, no weight decay} \\
iterations & $8000$ & $1500$ (land mesh $8000$) \\
batch size & $512$ & $256$ \\
OT cost & squared geodesic distance & spectral embedding (Section~\ref{sec:chords}) \\
assignment & \multicolumn{2}{l}{exact Hungarian (\texttt{scipy}), per component on the land mesh} \\
hardware & \multicolumn{2}{l}{one NVIDIA H100} \\
\bottomrule
\end{tabular}
\end{table}

\paragraph{Coupling overhead.}
With our small network on an H100, the CPU assignment and the cost
construction dominate the iteration time.  Table~\ref{tab:throughput} gives
dedicated $1000$-iteration probes at $B{=}512$.  Exact OT adds about
$3$--$4$ minutes to an $8000$-iteration run, small against the NLL
evaluations that dominate total runtime.  Pairwise SPD costs are computed with one batched eigendecomposition per
row block.  SPD throughput is CPU-bound and varies by a factor of $2$--$4$
with host load, so both SPD($2$) arms are timed in one measurement session.
Log-domain Sinkhorn is the cheaper alternative.

\begin{table}[h]
\centering
\caption{Training throughput (it/s) at $B{=}512$.}
\label{tab:throughput}
\begin{tabular}{lcccc}
\toprule
 & $S^2$ & $\mathbb T^2$ & $\mathbb H^2$ & SPD($2$) \\
\midrule
RFM (independent) & $162$ & $209$ & $124$ & $19.5$ \\
RO-CFM (OT coupling) & $31$ & $35$ & $25$ & $13.1$ \\
\bottomrule
\end{tabular}
\end{table}

\paragraph{Ablation settings.}
The Sinkhorn ablation uses $200$ log-domain entropic iterations at
regularization $0.05$ relative to the mean batch cost, then samples one
partner per row of the entropic plan.  This is not a permutation: row
marginals are exact and column marginals exact in expectation.  The
cut-locus-mask ablation replaces the pairing by a \emph{random admissible
matching}.  Pairs within $0.15\pi$ of the cut locus are forbidden (on $S^2$
equivalently $\dgeo>0.85\,\diam$, Hungarian on the indicator cost with
random tie-breaking), and no distance is otherwise minimized, so the
ablation isolates cut-locus avoidance from cost minimization.

\paragraph{Targets and bases.}
Table~\ref{tab:targets} lists the targets and base distributions.
Likelihood evaluation uses the same bases with their exact densities.  The
meshes are a procedurally generated genus-$1$ torus ($2{,}048$ vertices,
$4{,}096$ faces) and the Stanford bunny, both with a commute-time premetric
($40$ eigenfunctions).

\begin{table}[h]
\centering
\caption{Targets and base distributions.}
\label{tab:targets}
\small
\begin{tabular}{lll}
\toprule
manifold & target & base $p_0$ \\
\midrule
$S^2$ & vMF mixture, $4$ modes ($2$ antipodal), $\kappa{=}30$ & uniform \\
$\mathbb T^2$ & wrapped Gaussian mixture, $5$ modes, $\sigma{=}0.3$ & uniform \\
$\mathbb H^2$ & wrapped normals, $4$ modes at radius $1.8$, $\sigma{=}0.3$ & wrapped normal, scale $1.5$ \\
SPD($2$) & wrapped target, affine-invariant metric & wrapped Gaussian at $I$, scale $0.5$ \\
meshes & squared-eigenfunction density & area-uniform \\
earth ($S^2$) & volcano, earthquake, fire, flood; $80/10/10$ split & uniform \\
land mesh & fire, flood events & area-uniform per component, \\
 & & training-split component weights \\
\bottomrule
\end{tabular}
\end{table}

\paragraph{Evaluation.}
Exact likelihoods use \texttt{dopri5} with the instantaneous change of
variables, and few-step samples use projected Euler.  $W_1$ is computed by
exact matching on $1{,}500$ generated and $1{,}500$ target samples ($3$
sampling repetitions per seed, mean$\pm$std over seeds).  It uses the
geodesic distance on simple manifolds and the spectral premetric (the
training metric) on meshes.  $W_1@50$ evaluates the $50$-step
projected-Euler sampler, identical for all methods.

\paragraph{Software and assets.}
PyTorch~2.6 (CUDA~12.4), geoopt, torchdiffeq, and libigl.  The
implementation builds on the public RFM code
(\url{https://github.com/facebookresearch/riemannian-fm}).  The
coupling and chord algorithms are available at
\url{https://github.com/wenjie-cai-cdqg/rocfm}.  Assets: the RFM
codebase (CC BY-NC 4.0), the earth datasets as released by their authors,
and the Natural Earth 110m land polygons (public domain) for the land mesh.
All synthetic targets and meshes are generated with fixed seeds.

\section{Additional experiments and extended discussion}
\label{app:postsub}

All runs in this section follow the recipe of
Appendix~\ref{app:expdetails} with $3$ seeds (mean$\pm$std over seeds)
unless stated otherwise.

\paragraph{Sensitivity to the NFE quality threshold.}
Table~\ref{tab:simple} defines NFE-to-quality with one shared threshold
per manifold: $1.15\times$ the mean converged $W_1$ of both arms over all
seeds.  Table~\ref{tab:sharedthr} reports the converged $W_1$ with seed
standard deviations and compares this shared rule against a per-run
threshold ($1.15\times$ each run's own converged $W_1$).  On all four
manifolds the RFM curve lies above the RO-CFM curve at every NFE below the
largest, so a threshold shared at the converged level cannot reverse the
order of the mean curves.  On all four manifolds, the shared rule also keeps
or widens the step reduction of the per-run rule.

\begin{table}[h]
\centering
\caption{Median NFE to quality (RFM / RO-CFM) under a per-run threshold
and the shared threshold of Table~\ref{tab:simple}.  Converged $W_1$:
mean${\scriptstyle\pm}$std over $3$ seeds.  NFE grid
$\{1,2,3,4,6,8,12,20,50\}$, SPD $\{4,8,20,100\}$.}
\label{tab:sharedthr}
\begin{tabular}{lccc}
\toprule
manifold & converged $W_1$ (RFM / RO-CFM) & per-run rule & shared rule \\
\midrule
$S^2$ & $0.071{\scriptstyle\pm0.007}$ / $0.071{\scriptstyle\pm0.006}$ & $8$ / $2$ & $12$ / $2$ \\
$\mathbb T^2$ & $0.115{\scriptstyle\pm0.005}$ / $0.111{\scriptstyle\pm0.007}$ & $12$ / $3$ & $20$ / $2$ \\
$\mathbb H^2$ & $0.116{\scriptstyle\pm0.009}$ / $0.114{\scriptstyle\pm0.010}$ & $20$ / $6$ & $20$ / $6$ \\
SPD($2$) & $0.109{\scriptstyle\pm0.003}$ / $0.109{\scriptstyle\pm0.005}$ & $20$ / $8$ & $20$ / $8$ \\
\bottomrule
\end{tabular}
\end{table}

\paragraph{Ambient $W_1$ on the donut.}
Proposition~\ref{prop:chordbound} uses the ambient metric, so
Table~\ref{tab:mesh} adds an ambient ($3$D Euclidean) $W_1@50$ column from a
matched-recipe run of the same four configurations.  The premetric
$W_1@50$ of that run ($0.159$, $0.104$, $0.211$, and $0.146$, seed std at most
$0.006$) matches Table~\ref{tab:mesh} within seed noise.

\paragraph{Chords trained per embedding size.}
Figure~\ref{fig:ksweep} sweeps the embedding size $k$ for the jump defect
only.  Table~\ref{tab:perk} trains chords at each $k$ with both couplings
($1500$ iterations, batch $256$).  The premetric changes with $k$, so we
compare the ambient $W_1@50$.  At $k{=}40$ the jump fraction is estimated
from $19{,}968$ pairs ($0.134$), while Table~\ref{tab:mesh} used $2{,}048$
pairs ($0.11$).

\begin{table}[h]
\centering
\caption{Donut chords trained per embedding size $k$, with the independent
(RFM) and OT (RO-CFM) couplings.}
\label{tab:perk}
\begin{tabular}{rcccc}
\toprule
 & \multicolumn{2}{c}{ambient $W_1@50$} & jump fraction & final loss \\
\cmidrule(lr){2-3}
$k$ & RFM & RO-CFM & RFM / RO-CFM & RO-CFM \\
\midrule
$10$ & $0.185{\pm}0.010$ & $\mathbf{0.124}{\pm}0.007$ & $0.773$ / $0.042$ & $0.0182$ \\
$20$ & $0.209{\pm}0.008$ & $\mathbf{0.122}{\pm}0.007$ & $0.854$ / $0.029$ & $0.0160$ \\
$40$ & $0.227{\pm}0.008$ & $\mathbf{0.155}{\pm}0.010$ & $0.924$ / $0.134$ & $0.0098$ \\
$80$ & $0.235{\pm}0.008$ & $\mathbf{0.185}{\pm}0.009$ & $0.958$ / $0.224$ & $0.0064$ \\
$160$ & $0.237{\pm}0.008$ & $\mathbf{0.207}{\pm}0.009$ & $0.978$ / $0.322$ & $0.0040$ \\
\bottomrule
\end{tabular}
\end{table}

\paragraph{Higher dimensions.}
Table~\ref{tab:highdim} adds flat tori $\mathbb T^{16}$ and
$\mathbb T^{32}$ and the SPD cones of $3\times3$ and $4\times4$ matrices.
Sampling $4000$ points at the shared-threshold NFE takes $5$\,ms with
RO-CFM ($4$ steps) vs.\ $8$\,ms with RFM ($8$ steps) on $\mathbb T^{16}$,
$7$\,ms for both arms ($6$ steps) on $\mathbb T^{32}$, and $13$\,ms
($4$ steps) vs.\ $19$\,ms ($8$ steps) on SPD($4$).
The converged $W_1$ of the two arms agree on SPD($3$) ($0.328$/$0.329$) and
SPD($4$) ($0.628$/$0.629$).  On $\mathbb T^{32}$ the floor ratio of
Appendix~\ref{app:dsweep} is $1.33$, $1.40$, $1.45$, and $1.49\times$ at
$B{=}64$, $256$, $1024$, and $4096$.

\begin{table}[h]
\centering
\caption{Higher-dimensional benchmarks (RFM / RO-CFM).  NFE: median steps
at the shared threshold.  Training time includes the OT computation.
$^\ast$SPD($3$) timed sequentially.  SPD($4$) times are omitted because
CPU-bound SPD throughput varies with host load (Appendix~\ref{app:expdetails}).}
\label{tab:highdim}
\small
\begin{tabular}{lcccc}
\toprule
 & final loss & test NLL (oracle) & NFE & training time (s) \\
\midrule
$\mathbb T^{16}$ & $0.0876$ / $0.0275$ & $6.32$ / $5.96$ ($5.05$) & $8$ / $4$ & $43$ / $131$ \\
$\mathbb T^{32}$ & $0.0433$ / $0.0214$ & $13.13$ / $12.22$ ($8.50$) & $6$ / $6$ & $45$ / $118$ \\
SPD($3$) & $0.1205$ / $0.0178$ & -- & $8$ / $4$ & $166$ / $569^\ast$ \\
SPD($4$) & $0.0886$ / $0.0249$ & -- & $8$ / $4$ & -- \\
\bottomrule
\end{tabular}
\end{table}

\paragraph{Quality versus training time on the donut.}
Table~\ref{tab:wallclock} trains both path families with the OT coupling
for $113$ to $3000$ iterations.  At $113$ simulated iterations the training
time matches the $28$\,s of Table~\ref{tab:computematch}.

\begin{table}[h]
\centering
\caption{$W_1@50$ versus training time on the donut, OT coupling.  Training
time excludes evaluation.}
\label{tab:wallclock}
\small
\begin{tabular}{rcccccc}
\toprule
 & \multicolumn{3}{c}{simulated paths} & \multicolumn{3}{c}{chords} \\
\cmidrule(lr){2-4}\cmidrule(lr){5-7}
iterations & time (s) & premetric & ambient & time (s) & premetric & ambient \\
\midrule
$113$ & $27$ & $0.128{\pm}0.004$ & $0.133{\pm}0.007$ & $2$ & $0.158{\pm}0.005$ & $0.168{\pm}0.007$ \\
$250$ & $60$ & $0.124{\pm}0.002$ & $0.124{\pm}0.003$ & $5$ & $0.158{\pm}0.001$ & $0.168{\pm}0.004$ \\
$500$ & $123$ & $0.123{\pm}0.002$ & $0.123{\pm}0.003$ & $9$ & $0.162{\pm}0.001$ & $0.173{\pm}0.002$ \\
$1000$ & $245$ & $0.115{\pm}0.006$ & $0.117{\pm}0.010$ & $18$ & $0.164{\pm}0.004$ & $0.181{\pm}0.011$ \\
$1500$ & $367$ & $0.106{\pm}0.004$ & $0.105{\pm}0.005$ & $27$ & $0.154{\pm}0.004$ & $0.167{\pm}0.008$ \\
$3000$ & $737$ & $0.097{\pm}0.003$ & $0.095{\pm}0.003$ & $54$ & $0.140{\pm}0.003$ & $0.149{\pm}0.004$ \\
\bottomrule
\end{tabular}
\end{table}

\paragraph{Land mesh with simulated paths.}
Table~\ref{tab:landsim} compares chords and simulated paths on the land mesh,
both with the stratified OT coupling of Appendix~\ref{app:landmesh}.  The
chord rows reproduce the runs of Table~\ref{tab:earth}.  $750$ simulated
iterations take about as long as $8000$ chord iterations ($241$ vs.\
$258$\,s on fire).  ED is the chordal energy distance to the test split at
$50$ steps.  For reference, the training split has ambient $W_1$
$0.093$/$0.131$ and ED $0.0040$/$0.0032$ to the test split (fire/flood), and
the base has $0.307$/$0.245$ and $0.0457$/$0.0244$.

\begin{table}[h]
\centering
\caption{Land mesh, chords vs.\ simulated paths, OT coupling.  Lost steps:
training steps skipped because of a non-finite loss.}
\label{tab:landsim}
\small
\begin{tabular}{llrccccc}
\toprule
data & paths & iterations & it/s & lost steps (\%) & test NLL & ambient $W_1@50$ & ED$@50$ \\
\midrule
fire & chord & $8000$ & $31.2$ & $0.0$ & $-0.074{\pm}0.083$ & $0.213{\pm}0.004$ & $0.0289$ \\
fire & simulated & $8000$ & $3.8$ & $1.3$ & $0.743{\pm}0.326$ & $0.069{\pm}0.006$ & $0.0016$ \\
fire & simulated & $750$ & $3.1$ & $1.0$ & $0.494{\pm}0.143$ & $0.112{\pm}0.010$ & $0.0066$ \\
flood & chord & $8000$ & $26.1$ & $0.0$ & $0.762{\pm}0.027$ & $0.152{\pm}0.010$ & $0.0137$ \\
flood & simulated & $8000$ & $2.6$ & $30.7$ & $0.684{\pm}0.125$ & $0.073{\pm}0.005$ & $0.0013$ \\
flood & simulated & $750$ & $3.8$ & $29.3$ & $0.813{\pm}0.067$ & $0.099{\pm}0.001$ & $0.0027$ \\
\bottomrule
\end{tabular}
\end{table}

\paragraph{Extended discussion.}
These additional experiments clarify four practical trade-offs.  (i)~On the donut,
simulated paths with the OT coupling have a lower $W_1@50$ than chords at
every training time from $27$\,s to $12$\,min (Table~\ref{tab:wallclock}),
in part because each simulated iteration supervises $62B$ network targets
instead of $B$ (Appendix~\ref{app:ablations}).  At equal network
evaluations, the premetric family is also somewhat stronger ($0.121$ vs.\
$0.145$, Table~\ref{tab:computematch}).  The case for chords is the removed
sequential solve, not quality at matched time.  (ii)~On the land mesh,
chords give worse samples than simulated paths in ambient $W_1$ and ED, at
equal iterations and at equal time (Table~\ref{tab:landsim}).  At $50$ steps
on fire, $35\%$ of chord samples lie within the support radius of the
training events ($0.008$, ambient), versus $69\%$ for simulated paths at
$8000$ iterations and $35\%$ at $750$.  The exact NLL ranks
the two the other way on fire because it is evaluated only at test events
and cannot see mass placed on land without events.  The sphere also keeps a
lower NLL than the land mesh for the OT arms ($0.70$ nats on fire, $0.07$ on
flood; Table~\ref{tab:earth}), which reflects the density resolution of the
mesh (${\sim}2^\circ$ faces, $68$ and $76$ modes).  (iii)~Under the OT
coupling the ambient $W_1@50$ rises from $0.12$ at $k\le20$ to $0.21$ at
$k{=}160$ while the final loss falls (Table~\ref{tab:perk}).  The endpoint error tracks the jump fraction, not
the fit, as Proposition~\ref{prop:chordbound} predicts.  (iv)~On
$\mathbb T^{32}$ the few-step gain disappears (NFE $6$ for both arms) and the
floor ratio stays below $1.5\times$, as the dimension law of
Appendix~\ref{app:dsweep} predicts.  The OT coupling costs training time:
$3.1\times$ on $\mathbb T^{16}$ and $3.4\times$ on SPD($3$).

\end{document}